\documentclass[10pt,twocolumn,letterpaper]{article}
\usepackage[T1]{fontenc}   %
\usepackage[pagenumbers]{cvpr}

\usepackage{cuted} %

\usepackage{currfile} %

\usepackage{caption} %

\usepackage{booktabs}
\usepackage{multirow}
\usepackage{amsmath}
\usepackage{amssymb}
\usepackage{enumitem}
\usepackage{xcolor}
\setlist{nosep,leftmargin=*}
\definecolor{cvprblue}{rgb}{0.21,0.49,0.74}
\definecolor{rowgray}{gray}{0.93}
\usepackage[pagebackref,breaklinks,colorlinks,allcolors=cvprblue]{hyperref}
\usepackage{colortbl}
\usepackage{float}
\usepackage{placeins}
\usepackage{makecell}
\usepackage{tabularx}
\usepackage{algorithm}
\usepackage{algpseudocode}
\usepackage{fontawesome5}
\usepackage{xurl}
\makeatletter\renewcommand{\theHALG@line}{\arabic{algorithm}.\arabic{ALG@line}}\makeatother
\def\confName{CVPR}
\def\confYear{2027}

\newcommand{\cmark}{\checkmark}

\definecolor{grpbg}{gray}{0.92}\definecolor{frtext}{gray}{0.55}\definecolor{gainbg}{RGB}{226,238,250}
\newcommand{\grp}[2]{\multicolumn{#1}{c}{\cellcolor{grpbg}\textit{#2}} \\}   %
\newcommand{\fr}[1]{\textcolor{frtext}{#1}}   %

\newcommand{\ours}{RA-GRPO}   %
\newcommand{\g}[2]{#1$_{\textcolor{black!50}{\pm#2}}$}   %
\usepackage{pifont}\newcommand{\xmark}{\textcolor{black!40}{\ding{55}}}

\title{Who Drew That Pixel? Fine-Grained Visual Attribution for Image-to-Code Generation and Editing
}

\newcommand{\projectpage}{https://render-attribution.github.io}
\newcommand{\coderepo}{https://github.com/render-attribution/render-attribution}
\newcommand{\modelhub}{https://huggingface.co/render-attribution}
\definecolor{titlelink}{HTML}{3F6496}
\author{Hexuan Wang$^{1}$ \quad Zixian Ma$^{2}$ \quad Ranjay Krishna$^{2}$ \quad Jaemin Cho$^{1}$\\
$^{1}$Johns Hopkins University \quad $^{2}$University of Washington\\
{\tt\small \{hwang302, jaemin\}@jhu.edu \quad \{zixianma, ranjay\}@cs.washington.edu}\\[0.6em]
{\large\color{titlelink}\href{\projectpage}{\color{titlelink}\faGlobe\ Project Page}\qquad\href{\coderepo}{\color{titlelink}\faGithub\ Code}\qquad\href{\modelhub}{\color{titlelink}\raisebox{-0.15em}{\includegraphics[height=1.0em]{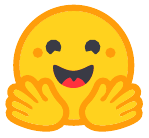}}\ Models}}}

\begin{document}
\twocolumn[{\renewcommand\twocolumn[1][]{#1}\maketitle
\begin{center}
\vspace{-4mm}
\includegraphics[width=\textwidth]{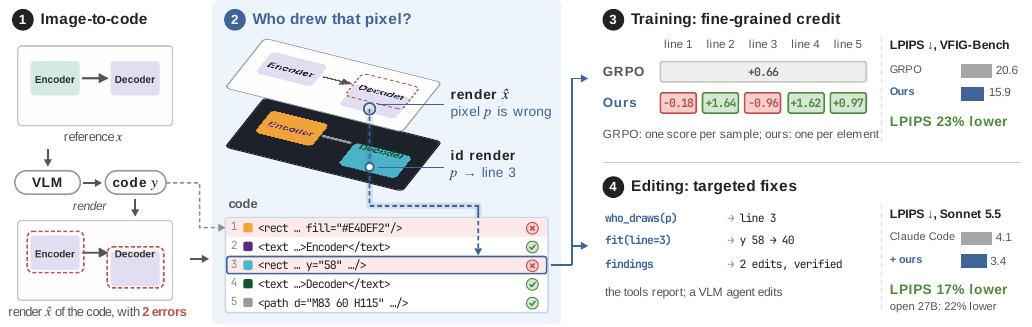}
\captionof{figure}{\textbf{Who drew that pixel?} Render attribution traces each rendered pixel back to the code that drew it, so visual feedback reaches the responsible code, as credit in reinforcement learning and as tools for a coding agent. (1) A VLM's code for a reference image renders with two errors (red dashed boxes): the Encoder box has the wrong color and the Decoder box sits too low. (2) An id render (\cref{sec:trace}) names the code line behind every pixel. (3) In training, each element's code receives its own credit instead of one score per sample. (4) At inference, tools tell a coding agent which line to edit and to what value. LPIPS $\times$100 on VFIG-Bench (\cref{tab:main_svg}; editing with 16 turns, \cref{tab:agent}).}
\label{fig:teaser}
\end{center}\vspace{2mm}}]

\begin{abstract}
Reinforcement learning for image-to-code generation typically rewards the overall visual similarity between rendered outputs and reference images. However, methods such as GRPO assign the same advantage to every token in a program, giving code that draws an element correctly the same learning signal as code that draws it incorrectly. To address this, we introduce \textbf{render attribution}, which traces rendered elements back to their source code, enabling fine-grained visual feedback. 
During training, we decompose the reference and rendered images into individual elements, match them one-to-one based on geometric similarity, and assign element-specific advantages to the responsible code tokens, even across shared definitions. Across five benchmarks (VFIG-Bench, VFIG-OOD, SVG-Bench Emoji, DaTikZ-v3, and Design2Code) spanning SVG, TikZ, and HTML with three different starting models, our method outperforms GRPO (e.g., 23\% lower LPIPS on VFIG-Bench), improving all 28 benchmark--metric comparisons with at most 1.3\% additional training-step time. With an additional code-aware reward and corresponding credit assignment, it also better preserves code structure and improves editability. As an agent tool, render attribution improves LPIPS by 17\% at the same turn budget even for a frontier agent (Claude Sonnet 5.5), and lets an open 27B agent surpass its 16-turn result in four turns with 84\% fewer tokens. By linking rendered elements to their code, render attribution turns visual feedback into precise guidance for learning and editing.

\end{abstract}

\section{Introduction}
\label{sec:intro}

Scientific figures, diagrams, icons and web pages are made with code, in languages such as TikZ, SVG and HTML. Code is what makes this content easy to change: a color is one attribute, a box moves by one number, and a style shared by twenty arrows changes all of them at once. Yet much of this content survives only as pixels, in papers and screenshots. Image-to-code generation recovers the program from the image~\cite{rodriguez2023starvector,belouadi2024detikzify,si2024design2code,he2026vfig}. A good program must render like the image and also keep the structure, such as groups and shared styles, that makes later edits easy.

There are two ways to obtain such a program. An image-to-code model writes it in one pass and is improved by reinforcement learning, which rewards the visual similarity between the render of each sampled program and the reference image~\cite{rodriguez2025rlrf,lin2026scitikzer,zhao2025vincicoder}. A coding agent starts from a draft and edits it over several turns, comparing its render with the image~\cite{liang2026renderloop,tang2026vectorharness}. In both cases the feedback describes the image as a whole, while the program consists of many separate pieces of code. GRPO~\cite{shao2024deepseekmath} gives every token of a program the same advantage, so the code that draws a correct arrow receives the same signal as the code that draws a misplaced box (\cref{fig:teaser}). Which code caused an improvement has to be inferred over many training steps from rewards that summarize the image. An agent faces the same gap: a difference image shows where the render is wrong, but not which of hundreds of lines to change (\cref{fig:tools}). For text, finer credit often relies on a value model, a process reward model or extra rollouts~\cite{schulman2017ppo,lightman2023verify,kazemnejad2024vineppo}. Graphics code is different: \emph{the renderer knows which code drew each pixel}.

We introduce \textbf{render attribution}, which reads this correspondence from the renderer and sends visual feedback to the code that drew each element (\cref{fig:teaser}). This requires answering two questions. The first is \emph{tracing}: which code drew which pixels? The renderer already decides where each piece of code lands, through explicit coordinates, TeX layout or browser layout, so we ask it directly. An \emph{id render} (\cref{sec:trace}) draws the program again with every piece of code that paints, such as an SVG shape or an HTML element, in its own unique color. Each pixel of this render then names the code behind it, and we call the pixels of one such piece an \emph{element}, such as a box or an arrow. Code that paints nothing by itself but decides how other elements look, such as an arrowhead shared by three arrows, is found by following the references in the code, such as an id or a class name (\cref{fig:shared}). The second is \emph{comparison}: how well is each element drawn? We compare it with the element of the reference image that it should reproduce, which we obtain by id-rendering the source program of the reference. Pixel overlap is a poor test, because a thin line two pixels off overlaps its reference nowhere although it is nearly right. We therefore match rendered and reference elements based on how close they are, then score how well each element matches in appearance, shape, and position (\cref{sec:score}).

\begin{figure*}[t]
\centering
\includegraphics[width=0.90\textwidth]{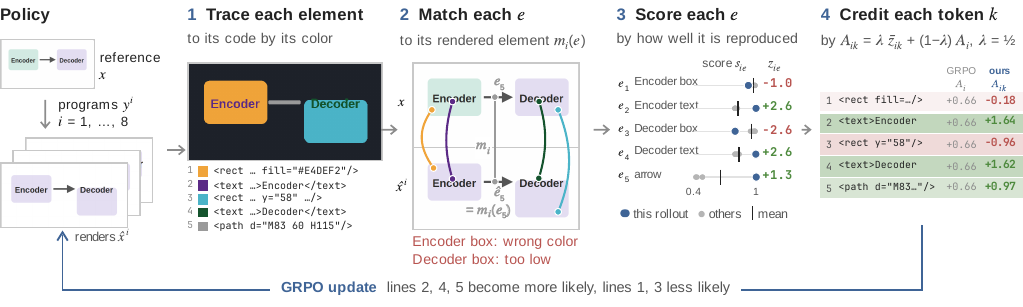}
\caption{\textbf{Render attribution in training.} The policy samples 8 programs $y^i$ per reference image $x$. (1) The id render traces each pixel to its code line. (2) Rendered elements are matched to reference elements (lines join the pairs). (3) Each element is scored and standardized over the 8 samples. (4) Each token receives its element's score mixed with the GRPO advantage (\cref{eq:adv}).
}
\label{fig:method}
\end{figure*}

Render attribution provides fine-grained feedback for both training and editing (\cref{fig:method,fig:tools}). In training (\cref{sec:credit}), we introduce \emph{element credit}, which directs each element's feedback to the code responsible for drawing it, rather than giving every token the same learning signal. This lets the model learn from correct and incorrect elements separately, even within the same program. 
With an additional reward for code quality, \emph{structure credit} extends this idea to groups and shared styles, encouraging the model to preserve code that is easy to edit. We call GRPO with render-attributed credit assignment RA-GRPO. Render attribution needs only one extra render per program and no learned model or extra rollouts, and in our training, element credit adds at most 1.3\% to the time of a training step. At inference (\cref{sec:tools}), the same pieces become tools for a coding agent: which line drew a pixel, what values would make an element match, and a list of fixes checked by rendering.

We train three 4B models with render attribution: VFIG-4B~\cite{he2026vfig} for SVG, SciTikZer-4B~\cite{lin2026scitikzer} for TikZ, and Qwen3-VL-4B~\cite{bai2025qwen3vl} fine-tuned for HTML. With the same reward, RA-GRPO improves on GRPO in all 28 benchmark--metric comparisons on VFIG-Bench, VFIG-OOD, SVG-Bench Emoji, DaTikZ-v3 and Design2Code, for example with 23\% lower LPIPS on VFIG-Bench, and also beats IR4RL~\cite{kaduri2026ir4rl}, which renders every program prefix. In SVG, the gain comes from where the credit goes, not from how much the advantages change (\cref{sec:why}). With an additional code-aware reward, structure credit keeps 53\% of the reference's groups (GRPO: 40\%), and its programs need the fewest changes even for edits no reward trains, such as deleting or restyling an element. As agent tools, render attribution lowers the LPIPS of Claude Code with Claude Sonnet 5.5 by 17\% at the same turn budget, although its drafts are already close to the reference, and lets the open Qwen3.8-27B surpass sixteen turns in four with 84\% fewer tokens. In both uses, the gain has the same source: visual feedback that reaches the code responsible for it.

\section{Related Work}
\label{sec:related}

\paragraph{Image-to-code generation.}
Vision-language models generate SVG for icons and illustrations~\cite{rodriguez2023starvector,yang2025omnisvg,wang2025internsvg} and for complex scientific figures~\cite{he2026vfig}, TikZ for scientific figures~\cite{belouadi2024detikzify,lin2026scitikzer}, and HTML for web pages~\cite{si2024design2code,laurencon2024websight,li2024sketch2code}, with charts as a related target~\cite{yang2024chartmimic}. Reinforcement learning with a reward computed on the render improves these models beyond supervised training~\cite{rodriguez2025rlrf,lin2026scitikzer,zhao2025vincicoder}. Recent rewards check more aspects of the render, such as geometric constraints~\cite{li2026geosvgrl}, rubric items judged by a vision-language model~\cite{ran2026ruler} or several rendering signals~\cite{xu2026gvrcoder}. Such fine-grained rewards still combine into one number per program, which reaches every token equally. We keep the reward and change how it is distributed over the code.

\paragraph{Fine-grained rewards and credit assignment.}
PPO~\cite{schulman2017ppo} distributes a sequence reward over tokens with a learned value function, and GRPO~\cite{shao2024deepseekmath} replaces it with a group baseline, one advantage per sample. Finer credit usually follows the time axis, through process rewards~\cite{lightman2023verify}, rewards per segment~\cite{wu2023finegrained}, Monte Carlo rollouts~\cite{kazemnejad2024vineppo}, the first statement where an execution trace diverges~\cite{kumar2026egca} or, for image-to-code, the progress of each rendered program prefix~\cite{kaduri2026ir4rl,ng1999shaping}. Render attribution assigns credit by space instead, by which element a token drew rather than when it was written. It needs no extra rollouts or prefix renders and does not depend on the writing order, which matters for HTML, where later code can move earlier elements. Visual-SDPO~\cite{dong2026visualsdpo} also traces visual defects, such as overlaps and clipped text, to the responsible statements and weights a self-distillation loss on them. We instead score every element against the reference, so correct code is rewarded as well as wrong code penalized, and use these scores, including those of shared definitions, as GRPO advantages.

\paragraph{Feedback for visual coding agents.}
Coding agents improve their output by reading execution feedback through tools~\cite{yang2024sweagent,wang2024codeact}, and self-refinement loops apply the same idea to generated code~\cite{madaan2023selfrefine}. For graphics, agents and refinement loops compare the render with the reference image~\cite{liang2026renderloop,cao2026drawai,tang2026vectorharness}, and RefineSVG~\cite{liu2026refinesvg} trains a model to correct its SVG from a residual map. These signals describe the image: where the render differs from the reference. Render attribution adds the link from those pixels to the code, so an agent can act on the responsible line.

\paragraph{Editability of generated code.}
Benchmarks for editing vector graphics ask models to change existing code~\cite{kuchar2025vectoredits,gupta2026vectorbench,rodriguez2026vectorgym,greisinger2026editikz}, and recent work recovers editable structure from graphics~\cite{tang2026vectorharness,park2026compositional}. We measure the editability of the model's own output, both by the code changes an edit needs and by an agent that edits from plain-language instructions.

\section{Render Attribution}
\label{sec:method}

\subsection{Problem Setup}
\label{sec:setup}

\paragraph{Images, code, and elements.}
Given a reference image $x$, a model generates a program $y$ (e.g., SVG, TikZ, or HTML), which a renderer $\mathcal{R}$ turns into an image $\hat{x}=\mathcal{R}(y)$. The goal is to reproduce $x$ with editable code. A \emph{drawing unit} is code that draws a visual object, such as a box, arrow, or text. We call the pixels drawn by each unit an \emph{element}. We denote the reference elements by $E_x=\{e_1,\ldots,e_M\}$ and rendered elements by $E_{\hat{x}}=\{\hat e_1,\ldots,\hat e_N\}$. %

\paragraph{Tasks: Generation and agentic editing.}
We study two settings. In \emph{generation}, a VLM $\pi_\theta$ generates $y$ from $x$ and is trained with reinforcement learning. Each training image has an original program $y^\star$ that produced it, $x=\mathcal{R}(y^\star)$, used to identify reference elements but not given to the model. In \emph{agentic editing}, an agent iteratively refines a draft program $y$ using visual feedback, without access to $y^\star$.

\paragraph{Background: Sequence-level feedback in GRPO.}
For each image $x$, GRPO~\cite{shao2024deepseekmath} samples $G$ programs $y^1,\ldots,y^G$ from $\pi_\theta$ and renders each into $\hat{x}^i=\mathcal{R}(y^i)$. Each program receives a visual similarity reward $r_i$, standardized across the group into an advantage $A_i$. GRPO assigns $A_i$ to every token of $y^i$, giving correctly and incorrectly drawn elements the same learning signal.

\subsection{Two Correspondence Challenges}
\label{sec:challenges}

To move beyond GRPO's sequence-level feedback, we need to evaluate visual elements separately and direct their feedback to the responsible code. This raises two challenges.

\paragraph{Challenge 1 (C1): Which code produced each rendered element?}
For each rendered element $\hat e\in E_{\hat{x}}$, we must identify the code responsible for drawing it, including code that affects its appearance without drawing pixels itself.

\paragraph{Challenge 2 (C2): How well is each reference element reproduced?}
To evaluate each reference element $e\in E_x$, we must first find its corresponding rendered element $\hat e\in E_{\hat{x}}$, if any, despite differences in position or appearance, and then measure how accurately $\hat e$ reproduces $e$.

We address C1 and C2 in \cref{sec:trace,sec:score}, then use them for training (\cref{sec:credit}) and editing (\cref{sec:tools}).

\subsection{Tracing Rendered Elements to Code (C1)}
\label{sec:trace}

\paragraph{Identifying pixels drawn by each unit.}
A renderer determines where each drawing unit appears in the image, through explicit coordinates, TeX layout, or browser layout. To recover this mapping, we produce an \textbf{id render} that identifies the drawing unit behind each pixel (\cref{fig:method}, step 1). For SVG and HTML, we render each unit in a unique color while preserving its geometry, so the color of a pixel identifies the unit that drew it. For TikZ, invisible markers inserted before drawing statements provide the corresponding mapping. This requires only one additional render per program, without a learned model (details for each language in \cref{app:lang}).

\begin{figure}[t]
\centering
\includegraphics[width=\linewidth]{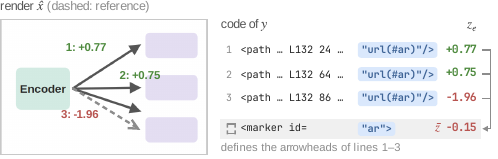}
\caption{\textbf{Shared definitions.} Three arrows use one arrowhead definition, the \texttt{<marker>}, by referring to its id \texttt{ar} (blue). The marker paints nothing by itself but draws the head of every arrow. Arrow 3 points at the wrong angle. Each arrow's code receives its own element advantage $z_e$, and the marker receives their mean $\bar z$.}
\label{fig:shared}
\end{figure}

\paragraph{Tracing shared definitions.}
Some code affects elements without drawing pixels independently; we call it a \textbf{shared definition}. For example, three SVG arrows may share one arrowhead definition (\cref{fig:shared}). We trace these dependencies through code: SVG ids and enclosing groups, CSS selectors in HTML, and named styles and scopes in TikZ. Each rendered element is therefore linked to both its drawing unit and the shared definitions that control its appearance.

\subsection{Matching and Scoring Elements (C2)}
\label{sec:score}

\paragraph{Matching corresponding elements.}
Knowing which code drew an element does not tell us whether it is correct. To evaluate each reference element, we first need to find its rendered counterpart. During training, we extract reference elements $E_x$ from the original program $y^\star$ using the same tracing process, then match them to the rendered elements $E_{\hat{x}}$ of the generated program $y$ (\cref{fig:method}, step 2). We seek an optimal partial one-to-one
matching, where each element can be matched at most once or left unmatched. We represent it as a function $m:E_x\rightarrow E_{\hat{x}}\cup\{\varnothing\}$, where $m(e)$ is the rendered element matched to $e$, or $\varnothing$ if $e$ is unmatched.

To compare elements even when they do not overlap, we use the Chamfer distance $d(e,\hat e)$~\cite{barrow1977chamfer}, which measures the distance between their pixels. We convert it into a similarity \mbox{$\mathrm{sim}(e,\hat e)=
\exp\left(-\frac{d(e,\hat e)^2}{2\tau^2}\right)$}, with $\mathrm{sim}(e,\varnothing)=0$, and find the one-to-one matching that maximizes total similarity:
\[
m = \arg\max_{f\in\mathcal{M}}\sum_{e\in E_x}\mathrm{sim}\big(e,f(e)\big),
\]
where $\mathcal{M}$ is the set of all valid partial one-to-one matching functions and $\tau$ is 3\% of the image's diagonal length. We find the optimal matching using the Hungarian algorithm~\cite{kuhn1955hungarian}. Pairs with similarity below $10^{-3}$ are discarded, leaving both elements unmatched. \Cref{app:matchacc} measures how reliable the tracing and matching are.

\paragraph{Scoring local visual fidelity.}
After matching, we evaluate how accurately each reference element $e$ is reproduced by $y$ (\cref{fig:method}, step 3). Its visual fidelity score combines appearance and geometry as $s_e=\tfrac12( a_e+g_e)$, with 
\[
a_e = 1-\mathrm{LPIPS}_e(\hat x, x),\quad g_e = \frac{1}{|T|}\sum_{t\in T}\mathrm{Dice}_t\big(e, m(e)\big).
\]
The appearance term $a_e$ averages LPIPS over the pixels of $e$ and uses only its low-level VGG features~\cite{zhang2018lpips,simonyan2015iclr} to capture differences in color, stroke, and texture.
The geometry term $g_e$ is the average tolerant Dice score~\cite{dice1945measures}
over a set of pixel tolerances $T$.
$\mathrm{Dice}_t$ treats pixels within \(t\) pixels of the other element as matched.
We average over
$T=\{0,1,2,4,\ldots,64\}$ at $512\times512$ resolution to capture both small and large geometric errors: a line shifted by two pixels should score better than one shifted by twenty, even when neither overlaps its reference exactly. Unmatched elements receive $g_e=0$.

\begin{figure*}[t]
\centering
\includegraphics[width=\linewidth]{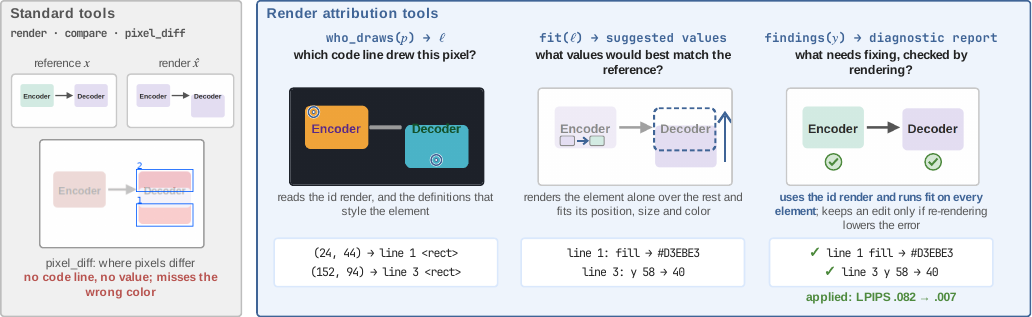}
\caption{\textbf{Attribution tools for a coding agent.} Standard tools show where the render differs, not which code to change, and miss the Encoder's wrong color. \texttt{who\_draws} reads the id render, \texttt{fit} estimates an element's values by rendering it alone, and \texttt{findings} returns the edits that re-rendering confirms.
}
\label{fig:tools}
\end{figure*}

\begin{figure}[t]
\centering
\includegraphics[width=\linewidth]{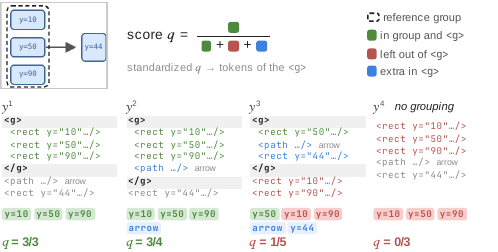}
\caption{\textbf{Structure credit.} All samples render the same image but group it differently in code. The score $q$ counts the elements of the reference group and the sample's \texttt{<g>}; its standardized value goes to the \texttt{<g>} tokens.
}
\label{fig:struct}
\end{figure}

\begin{figure*}[t]
\centering
\includegraphics[width=0.95\linewidth]{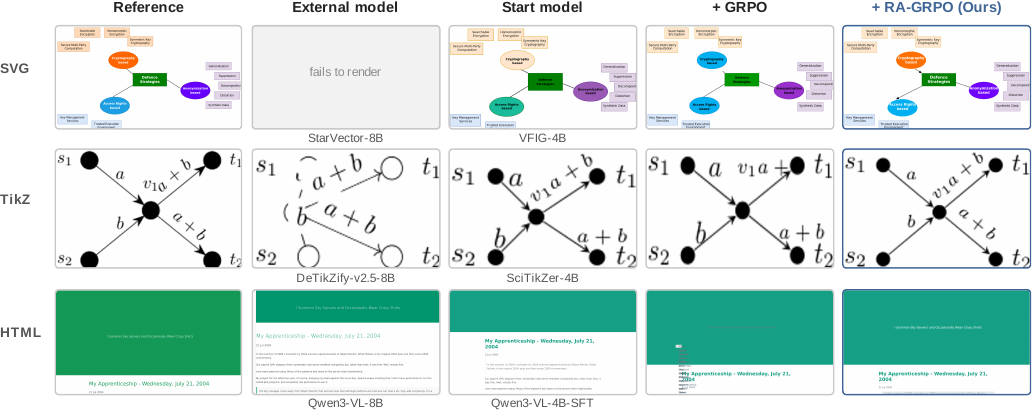}
\caption{\textbf{Qualitative comparison.} Other models miss or misdraw elements: node colors (SVG), oversized or misplaced labels (TikZ), a broken text column or a short banner (HTML).
}
\label{fig:qual}
\end{figure*}

\subsection{RA-GRPO: Training with Render Attribution}
\label{sec:credit}
We introduce \textbf{RA-GRPO}, which combines GRPO's program-level advantage with fine-grained advantages assigned to the code responsible for each rendered element. For token $k$ in sampled program $y^i$, the final advantage is \begin{equation}
A_{ik} = (1-\lambda) A_i + \lambda \bar z_{ik},
\label{eq:adv}
\end{equation}

where $A_i$ is the global, program-level advantage, $\bar z_{ik}$ is the local advantage attributed to token $k$, and $\lambda = 0.5$. We describe how each is computed below.

\paragraph{Program-level advantage $A_i$.}
As in GRPO, each sampled program $y^i$ receives a reward $r_i$, standardized across the $G$ samples into its program-level advantage $A_i$. We compute $r_i$ using an appearance reward:
\[
\begin{gathered}
r_i=R_{\mathrm{app}}(y^i)=\tfrac12\big[(1-\mathrm{LPIPS})+F_1\big],\\
F_1=2\textstyle\sum_{e\in E_x}\mathrm{sim}\big(e,m(e)\big)\big/\big(|E_x|+|E_{\hat{x}}|\big),
\end{gathered}
\]
where $F_1$ is the similarity-weighted matching F1 (\cref{sec:score}). Here \mbox{$1-\mathrm{LPIPS}$} measures image similarity and $F_1$ measures global element matching.

\paragraph{Element credit $\bar z_{ik}$.}
We use each reference element's local fidelity score to assign credit to the code responsible for reproducing it.
Let $s_{ie}$ be the score of reference element $e$ in sample $y^i$ (\cref{sec:score}). We standardize these scores across the $G$ samples:
$
z_{ie}=(s_{ie}-\mu_e) /\max(\sigma_e,\epsilon),
$
where $\mu_e$ and $\sigma_e$ are the mean and standard deviation of $s_{ie}$ over the group and $\epsilon$ is a small constant that keeps tiny differences from growing into large scores. $z_{ie}$ is positive when $y^i$ draws $e$ better than the group does on average and negative when it draws it worse, whatever the program scores as a whole. Let $\mathcal{E}_{ik}$ be the set of reference elements whose responsible code in sample $y^i$ contains token $k$. A token $k$ receives the local advantage 
$
\bar z_{ik} = \frac{1}{|\mathcal{E}_{ik}|}
\sum_{e\in\mathcal{E}_{ik}} z_{ie}
$ (\cref{fig:method}, step 4). Most tokens belong to one element, while a shared definition receives the mean score of its users ($\bar z$ in \cref{fig:shared}). A token that no element reaches, such as the program header or the code of an unmatched element, keeps $A_i$. We then rescale the token advantages of each image's samples by one common factor so that their total magnitude equals GRPO's. RA-GRPO thus changes where the advantage goes, not its total.%

\paragraph{Code-aware reward and structure credit.}
Visual fidelity alone does not capture how code is organized: two programs may render similar images but differ in whether related elements are grouped together. To improve code quality, we extend both components of RA-GRPO.

For the program-level advantage $A_i$, we replace the appearance reward with a code-aware reward that evaluates visual fidelity, code structure, and editability:
\[
R_{\mathrm{code}} = \tfrac13\big[(1-\mathrm{LPIPS})+F_1+\tfrac12(\mathrm{Rel}+E)\big],
\]
where $\mathrm{Rel}$ measures how well the generated program preserves the reference's groups and shared styles, while $E$ measures editability through code changes needed to move a group or recolor a shared style, relative to the reference.

For the local advantage $\bar z_{ik}$, we also assign structure credit to shared definitions. We consider each shared definition in $y^\star$ controlling at least two elements. Using element matching, we locate the corresponding elements in each sample $y^i$ and find the generated definition that best preserves their grouping. We score the overlap of their controlled element sets with a Jaccard-style score (\cref{app:alg}), as illustrated in \cref{fig:struct}. These scores are standardized across the $G$ samples, and the resulting advantages are assigned to the corresponding definition's tokens. For tokens receiving both element and structure credit, we first average the advantages within each category, then average the two results to get $\bar z_{ik}$ in \cref{eq:adv}.

Unless otherwise stated, all experiments use the appearance reward with element credit. Only \cref{sec:code} additionally evaluates the code-aware reward and structure credit.

\begin{table}[t]
\centering\scriptsize   %
\renewcommand{\arraystretch}{0.92}
\setlength{\tabcolsep}{5pt}
\begin{tabular}{@{}lccccc@{}}
\toprule
  & steps & \makecell{wall-clock (h)} & sec / step & \makecell{avg.\ tokens\\per program} & \makecell{extra time\\vs.\ GRPO} \\
\midrule
SVG & 150 & 13.7 & 328 & 2.7k & +0.1\% \\
TikZ & 200 & 8.5 & 153 & 0.65k & +1.3\% \\
HTML & 300 & 7.2 & 87 & 0.39k & +1.3\% \\
\bottomrule
\end{tabular}
\caption{\textbf{Training cost} of one \ours{} run on two GPUs.}
\label{tab:traincost}
\end{table}

\begin{table*}[t]
\centering
\scriptsize
\setlength{\tabcolsep}{3.6pt}
\renewcommand{\arraystretch}{1.0}
\resizebox{\textwidth}{!}{%
\begin{tabular}{@{}l ccccc ccccc ccccc@{}}
\toprule
 & \multicolumn{5}{c}{VFIG-Bench} & \multicolumn{5}{c}{VFIG-OOD} & \multicolumn{5}{c}{SVG-Bench Emoji$^\dagger$} \\
\cmidrule(lr){2-6}\cmidrule(lr){7-11}\cmidrule(l){12-16}
Model & DreamSim$\uparrow$ & DINO$\uparrow$ & SSIM$\uparrow$ & LPIPS$\downarrow$ & Render$\uparrow$ & DreamSim$\uparrow$ & DINO$\uparrow$ & SSIM$\uparrow$ & LPIPS$\downarrow$ & Render$\uparrow$ & DreamSim$\uparrow$ & DINO$\uparrow$ & SSIM$\uparrow$ & LPIPS$\downarrow$ & Render$\uparrow$ \\
\midrule
\grp{16}{Proprietary models}
\fr{Claude Sonnet 5.5} & \fr{97.2} & \fr{97.6} & \fr{92.0} & \fr{5.7} & \fr{100.0} & \fr{92.3} & \fr{91.1} & \fr{66.0} & \fr{20.7} & \fr{98.0} & \fr{96.2} & \fr{94.5} & \fr{87.2} & \fr{12.3} & \fr{100.0} \\
\fr{GPT-5.2} & \fr{88.0} & \fr{91.8} & \fr{56.7} & \fr{49.0} & \fr{100.0} & \fr{84.1} & \fr{85.2} & \fr{44.0} & \fr{49.3} & \fr{96.0} & \fr{83.7} & \fr{79.4} & \fr{73.4} & \fr{44.8} & \fr{100.0} \\
\fr{Gemini 3 Flash} & \fr{91.0} & \fr{92.3} & \fr{74.1} & \fr{23.4} & \fr{97.0} & \fr{85.8} & \fr{85.7} & \fr{56.0} & \fr{32.9} & \fr{91.9} & \fr{77.5} & \fr{73.8} & \fr{73.4} & \fr{41.8} & \fr{97.5} \\
\grp{16}{Open-source models}
Qwen3.8-27B & 87.7 & 90.4 & 67.6 & 29.2 & 96.5 & 82.1 & 82.9 & 54.2 & 40.6 & 98.0 & \textbf{76.9} & \textbf{76.1} & \textbf{74.2} & \textbf{30.1} & 90.5 \\
Qwen3-VL-4B & 60.1 & 65.7 & 50.1 & 62.3 & 80.5 & 46.3 & 47.4 & 55.2 & 71.0 & 98.0 & 40.7 & 43.8 & 60.9 & 55.3 & 78.5 \\
StarVector-8B$^\dagger$ & 30.8 & 31.0 & 15.9 & 67.7 & 25.0 & 29.7 & 28.1 & 25.6 & 69.1 & 41.4 & 59.1 & 60.5 & 68.1 & 41.8 & 84.5 \\
VFIG-4B (start) & 89.7 & 92.4 & 71.6 & 23.4 & 98.5 & 86.4 & 86.4 & 53.1 & 36.1 & 99.0 & 57.3 & 56.5 & 66.5 & 47.7 & 88.0 \\
\grp{16}{RL from VFIG-4B}
+ GRPO & 88.6 & 91.2 & 74.8 & 20.6 & 97.0 & 86.3 & 85.8 & 55.2 & 31.2 & 97.5 & 61.9 & 61.4 & 70.5 & 45.5 & 92.5 \\
+ \ours{} (ours) & \textbf{92.2} & \textbf{93.7} & \textbf{79.7} & \textbf{15.9} & \textbf{100.0} & \textbf{90.1} & \textbf{89.3} & \textbf{56.8} & \textbf{27.9} & \textbf{99.5} & 66.0 & 64.2 & 71.6 & 41.5 & \textbf{93.0} \\
\rowcolor{gainbg} Gain over GRPO & \g{+3.6}{1.9} & \g{+2.5}{2.0} & \g{+4.9}{1.9} & \g{+4.7}{1.7} & +3.0 & \g{+3.8}{2.4} & \g{+3.4}{2.4} & \g{+1.6}{1.3} & \g{+3.2}{1.9} & +2.0 & \g{+4.0}{3.6} & \g{+2.8}{3.0} & \g{+1.1}{4.0} & \g{+4.1}{2.6} & +0.5 \\
\bottomrule
\end{tabular}}
\caption{\textbf{SVG generation.}
Values $\times$100. Within a start model, rows differ only in the credit. Gain: \ours{} $-$ GRPO, sign flipped for $\downarrow$ metrics; subscript: half-width of the paired 95\% bootstrap interval. Bold: best non-proprietary result per column; proprietary models (gray) are trained on undisclosed data and listed for reference. Render: share of programs that render (\%). $\dagger$: trained on SVG-Bench Emoji.
}
\label{tab:main_svg}
\end{table*}

\subsection{Attribution Tools for Coding Agents}
\label{sec:tools}

We now turn to agentic editing, where visual errors must be traced back to code at inference time. Alongside Claude Code's existing tools for rendering programs and visualizing differences from the reference image $x$~\cite{claudecode}, we provide three tools built on render attribution (\cref{fig:tools}).

\paragraph{\texttt{who\_draws}$(p)\rightarrow \ell$: which code drew this pixel?}
Given a pixel $p$ in the rendered image $\hat{x}$, the tool uses the id render to return the code line $\ell$ that drew it, along with any shared definitions affecting its appearance (\cref{sec:trace}). In \cref{fig:tools}, a pixel in the Decoder box leads to line 3.

\paragraph{\texttt{fit}$(\ell)\rightarrow$ suggested values: what values would best match the reference?}
Given a code line $\ell$, the tool estimates the position, size, colors, and stroke width that make its rendered element best match the reference image $x$. To do this efficiently, we render the element and the rest of the program separately, then test candidate positions and sizes by moving the element's pixels rather than repeatedly rendering the program. This allows hundreds of candidates to be evaluated in under a second. Colors are estimated directly from the reference pixels. In \cref{fig:tools}, the tool suggests moving the Decoder box from $y=58$ to $40$ and correcting the Encoder box's fill color.

\paragraph{\texttt{findings}$(y)\!\rightarrow\!$ diagnostic report: what needs fixing?}
While \texttt{who\_draws} and \texttt{fit} require the agent to select individual pixels or code lines, \texttt{findings} automatically analyzes the rendered image and produces a diagnostic report of visual errors and suggested edits. It uses the id render to locate the code responsible for rendered elements, then estimates adjustments to their position, size, colors, and stroke width using the same fitting methods as \texttt{fit}. It also proposes removing rendered elements that match nothing in $x$ and adding elements where $x$ has ink that the render does not draw. Each proposed edit is applied to the code and rendered for verification. An edit is kept only if its local error decreases, the overall pixel error and LPIPS do not increase, and no other element changes. The report ranks errors by their contribution to pixel error and includes verified fixes as exact text edits. In \cref{fig:tools}, it identifies and verifies both errors, including the color error missed by the difference map. Applying these edits reduces LPIPS from $0.082$ to $0.007$. The agent decides which edits to apply.

\section{Experiments}
\label{sec:exp}

\subsection{Training Setup}
\label{sec:training_setup}

\paragraph{Tasks and start models.}
We train one model per domain, each from a public 4B image-to-code model where one exists: VFIG-4B~\cite{he2026vfig} for SVG and SciTikZer-4B~\cite{lin2026scitikzer} for TikZ. Lacking a public 4B model for HTML, we fine-tune Qwen3-VL-4B~\cite{bai2025qwen3vl} on WebSight~\cite{laurencon2024websight} and start from it. Each language has about 3k training images.

\paragraph{Benchmarks and metrics.}
For SVG we use VFIG-Bench and its out-of-distribution split VFIG-OOD~\cite{he2026vfig}, which contain complex scientific figures, and the emoji test set of SVG-Bench~\cite{rodriguez2023starvector}. For TikZ we use the test split of DaTikZ-v3 from the DeTikZify project~\cite{belouadi2024detikzify,belouadi2025tikzero}, and for HTML Design2Code~\cite{si2024design2code}. We score each benchmark with the metrics used by prior work on it, such as LPIPS~\cite{zhang2018lpips}, SSIM~\cite{wang2004ssim} and DINOv2 similarity~\cite{oquab2023dinov2} for SVG, and we add DreamSim~\cite{fu2023dreamsim} to all of them as a common perceptual measure. Programs that fail to render are not dropped; they are scored as failures. For reference, each table also lists proprietary models and open-source models of the same language, from Qwen3-VL to specialist models of 8B parameters.

\paragraph{Training.}
We sample $G=8$ programs per image at temperature 0.8. All experiments use the appearance reward (\cref{sec:credit}) except that of \cref{sec:code}. GRPO and RA-GRPO use the same reward, data, learning rate, KL settings, number of steps and handling of failed programs (\cref{app:alg}), differing only in token-level credit assignment. We compare the final checkpoints of one run each. RA-GRPO uses element credit with the appearance reward and adds structure credit with the code-aware reward. Each run uses two NVIDIA RTX PRO 6000 GPUs, and RA-GRPO adds at most 1.3\% to the training time (\cref{tab:traincost,app:cost}). \Cref{app:setup} lists all training and evaluation settings.

\subsection{Image-to-Code Generation}
\label{sec:gen}

\begin{table}[t]
\centering
\scriptsize
\setlength{\tabcolsep}{3pt}
\renewcommand{\arraystretch}{1.0}
\resizebox{\linewidth}{!}{%
\begin{tabular}{@{}l ccccccc@{}}
\toprule
DaTikZ-v3 & DreamSim$\uparrow$ & SigLIP$\uparrow$ & LPIPS$\downarrow$ & KID$\downarrow$ & cBLEU$\uparrow$ & TED$\downarrow$ & Compile$\uparrow$ \\
\midrule
\grp{8}{Proprietary models}
\fr{Claude Sonnet 5.5} & \fr{78.0} & \fr{86.9} & \fr{37.9} & \fr{79.8} & \fr{2.35} & \fr{62.8} & \fr{79.0} \\
\fr{GPT-5.2} & \fr{72.8} & \fr{84.5} & \fr{50.1} & \fr{87.6} & \fr{2.84} & \fr{64.9} & \fr{77.3} \\
\fr{Gemini 3 Flash} & \fr{80.5} & \fr{88.5} & \fr{39.1} & \fr{52.2} & \fr{3.98} & \fr{62.8} & \fr{82.9} \\
\grp{8}{Open-source models}
Qwen3-VL-4B & 50.3 & 69.4 & 63.8 & 463.6 & 0.44 & 77.9 & 49.1 \\
DeTikZify-v2.5-8B & 78.0 & 88.5 & 47.4 & 24.5 & 2.92 & 58.2 & 89.0 \\
SciTikZer-4B (start) & 79.7 & 89.7 & 48.6 & 25.2 & 3.26 & 56.4 & 92.3 \\
\grp{8}{RL from SciTikZer-4B}
+ GRPO & 79.6 & 89.5 & 48.2 & 26.5 & 3.17 & 56.8 & 92.1 \\
+ IR4RL~\cite{kaduri2026ir4rl} & 80.0 & 90.0 & 48.4 & 23.9 & 2.86 & 56.5 & 93.3 \\
+ \ours{} (ours) & \textbf{83.4} & \textbf{91.9} & \textbf{44.8} & \textbf{16.1} & \textbf{3.59} & \textbf{55.0} & \textbf{96.1} \\
\rowcolor{gainbg} Gain over GRPO & \g{+3.8}{1.5} & \g{+2.4}{1.1} & \g{+3.4}{0.9} & \g{+10.5}{9.0} & \g{+0.43}{0.48} & \g{+1.7}{1.1} & +4.0 \\
\bottomrule
\end{tabular}}
\caption{\textbf{TikZ generation.} DaTikZ-v3 test, 519 images. Values $\times$100, KID $\times10^3$. DeTikZify-v2.5-8B is tested on its own benchmark. IR4RL: same start model, data and 200 steps, which take it 1.8 times as long. Gain and bold as in \cref{tab:main_svg}. Compile: share of programs that compile (\%).}
\label{tab:main_tikz}
\end{table}

\begin{table}[t]
\centering
\scriptsize
\setlength{\tabcolsep}{3pt}
\renewcommand{\arraystretch}{1.0}
\resizebox{\linewidth}{!}{%
\begin{tabular}{@{}l cccccc@{}}
\toprule
Design2Code & DreamSim$\uparrow$ & Block$\uparrow$ & Text$\uparrow$ & Position$\uparrow$ & Color$\uparrow$ & CLIP$\uparrow$ \\
\midrule
\grp{7}{Proprietary models}
\fr{Claude Sonnet 5.5} & \fr{96.3} & \fr{92.8} & \fr{98.3} & \fr{94.8} & \fr{95.7} & \fr{93.6} \\
\fr{GPT-5.2} & \fr{91.4} & \fr{90.6} & \fr{98.0} & \fr{91.7} & \fr{92.2} & \fr{92.1} \\
\fr{Gemini 3 Flash} & \fr{89.6} & \fr{89.6} & \fr{96.5} & \fr{89.0} & \fr{89.2} & \fr{91.3} \\
\grp{7}{Open-source models}
Qwen3-VL-4B & 51.9 & 42.4 & 45.6 & 38.6 & 39.6 & 81.0 \\
Qwen3-VL-8B & 63.1 & 60.6 & 64.7 & 55.7 & 57.1 & 83.4 \\
Qwen3-VL-4B-SFT (start) & 67.8 & 67.0 & 73.2 & 61.9 & 64.0 & 84.5 \\
\grp{7}{RL from Qwen3-VL-4B-SFT}
+ GRPO & 72.0 & 69.0 & 74.2 & 64.8 & 65.7 & 85.8 \\
+ \ours{} (ours) & \textbf{77.7} & \textbf{77.4} & \textbf{82.9} & \textbf{72.9} & \textbf{73.2} & \textbf{87.2} \\
\rowcolor{gainbg} Gain over GRPO & \g{+5.7}{2.4} & \g{+8.4}{3.7} & \g{+8.7}{3.8} & \g{+8.1}{3.4} & \g{+7.5}{3.3} & \g{+1.4}{0.7} \\
\bottomrule
\end{tabular}}
\caption{\textbf{HTML generation.} Design2Code, 484 pages. Values $\times$100. Gain and bold as in \cref{tab:main_svg}. Broken pages render blank.}
\label{tab:main_html}
\end{table}

\paragraph{RA-GRPO outperforms GRPO across all benchmarks.}
\cref{tab:main_svg,tab:main_tikz,tab:main_html} compare GRPO and RA-GRPO under the same starting models and training settings. The ``Gain over GRPO'' rows show improvements on all 28 benchmark--metric comparisons across five benchmarks spanning SVG, TikZ, and HTML, including VFIG-OOD and SVG-Bench Emoji, whose images differ from the training data. \cref{fig:qual} provides qualitative examples of these improvements, and \cref{app:qual} shows more.

\paragraph{RA-GRPO outperforms IR4RL.}
In \cref{tab:main_tikz}, the RA-GRPO row outperforms IR4RL~\cite{kaduri2026ir4rl} on all seven metrics. IR4RL assigns credit along generation steps by rendering each program prefix. Both methods use the same starting model, training data, and number of steps, but IR4RL takes 1.8 times as long per training step. We provide IR4RL reimplementation details in \cref{app:setup}.

\subsection{Why Fine-Grained Element Credit Matters}
\label{sec:why}

\begin{table}[t]
\centering
\small
\setlength{\tabcolsep}{3.5pt}
\resizebox{\linewidth}{!}{%
\begin{tabular}{@{}l ccc cccc@{}}
\toprule
 & element & local & shared & & & & \\
 & credit & fidelity & defs. & DreamSim$\uparrow$ & DINO$\uparrow$ & SSIM$\uparrow$ & LPIPS$\downarrow$ \\
\midrule
GRPO & \xmark & \xmark & \xmark & 88.6 & 91.2 & 74.8 & 20.6 \\
 & \cmark & \xmark & \xmark & 91.9 & \textbf{94.0} & 78.9 & 16.9 \\
 & \cmark & \cmark & \xmark & 90.2 & 91.9 & 74.4 & 18.6 \\
 & \cmark & \xmark & \cmark & 89.9 & 91.5 & 76.3 & 19.7 \\
 \ours & \cmark & \cmark & \cmark & \textbf{92.2} & 93.7 & \textbf{79.7} & \textbf{15.9} \\
\midrule
\color{black!55}Shuffled attribution & \color{black!55}\cmark & \color{black!55}\cmark & \color{black!55}\cmark & \color{black!55}90.1 & \color{black!55}92.8 & \color{black!55}71.4 & \color{black!55}22.7 \\
\bottomrule
\end{tabular}}
\caption{\textbf{What matters in credit assignment?} VFIG-Bench, values $\times$100, appearance reward, same training budget. \emph{Element credit}: element-specific advantages (\cref{sec:credit}). \emph{Local fidelity}: use $s_e$ instead of matching similarity $\mathrm{sim}$ (\cref{sec:score}). \emph{Shared definitions}: extend credit to shared code (\cref{sec:trace}). \emph{Shuffled attribution}: assign advantages to random code instead of responsible code.}
\label{tab:ablation}
\end{table}

\begin{table*}[t]
\centering
\small
\setlength{\tabcolsep}{4pt}
\resizebox{0.88\textwidth}{!}{%
\begin{tabular}{@{}llcc ccc ccc@{}}
\toprule
 & & & appearance & \multicolumn{3}{c}{structure kept} & \multicolumn{3}{c}{editability} \\
\cmidrule(lr){4-4}\cmidrule(lr){5-7}\cmidrule(l){8-10}
model & reward & \makecell{structure\\credit}
& DreamSim$\uparrow$
& shared fill$\uparrow$ & groups$\uparrow$ & containment$\uparrow$
& edit cost, all$\uparrow$ & edit cost, unseen$\uparrow$ & agent edits$\uparrow$ \\
\midrule
VFIG-4B (start) & -- & -- & 89.7 & 51.7 & 26.6 & 38.1 & 84.1 & 80.3 & 66.0 \\
\midrule
\multirow{2}{*}{GRPO}
 & appearance & -- & 88.6 & 37.8 & 24.9 & 39.1 & 80.5 & 75.7 & 66.0 \\
 & code-aware & -- & 90.1 & 67.7 & 40.0 & 56.0 & 91.3 & 89.1 & 55.0 \\
\midrule
\multirow{3}{*}{\ours}
 & appearance & \xmark & \textbf{92.2} & 26.6 & 19.1 & 24.4 & 84.3 & 79.1 & \textbf{70.0} \\
 & code-aware & \xmark & 91.0 & \textbf{68.7} & 38.4 & 53.6 & 88.7 & 85.8 & 69.0 \\
 & code-aware & \cmark & 90.8 & 66.8 & \textbf{53.2} & \textbf{80.2} & \textbf{92.8} & \textbf{92.0} & \textbf{70.0} \\
\bottomrule
\end{tabular}}
\caption{\textbf{Structure credit improves code organization and editability.} VFIG-Bench (200 SVG images), values $\times$100. All RA-GRPO rows use element credit, with structure credit enabled only where indicated (\cref{sec:credit}). Agent edits use the same 100 tasks across models.}
\label{tab:code}
\end{table*}

\paragraph{GRPO ignores within-program differences.}
Across 256 sampled programs per starting model, GRPO's program-level advantage $A_i$ and the local element advantage $z_{ie}$ have opposite signs for 36\%, 38\%, and 27\% of element tokens in SVG, TikZ, and HTML, respectively. This highlights differences that sequence-level credit cannot capture. \cref{fig:method} illustrates this: a program receives a positive advantage even though two of its boxes are drawn incorrectly.

\paragraph{Correct attribution matters.}
\cref{tab:ablation} examines the roles of element credit, local fidelity scoring, and shared-definition credit. Assigning local advantages to the responsible code provides most of the improvement, while shuffling the attribution loses the gains in SSIM and LPIPS. Local fidelity scoring and shared-definition credit work best together, giving the strongest DreamSim, SSIM, and LPIPS.

\subsection{Attribution Tools for Coding Agents}
\label{sec:agent}

\paragraph{Setup.}
We evaluate Claude Code~\cite{claudecode} with two models, the frontier Claude Sonnet 5.5 and the open Qwen3.8-27B, on 100 VFIG-Bench images. Each agent starts from an SVG draft generated by itself without tools and aims to reproduce the reference image. Both settings have Claude Code's tools, such as Bash, Read, and Edit, with Python and image libraries available through Bash, plus tools for rendering the program, displaying it alongside the reference, and visualizing their differences. With attribution tools, the agent also receives our three tools (\cref{sec:tools}), introduced in one extra paragraph of the prompt (\cref{app:agent}). The visual comparison tools additionally include the diagnostic report from \texttt{findings} in their outputs. We evaluate turn budgets $K\in\{2,4,8,16\}$, where each turn is one model call that may issue multiple tool calls. The budget is stated in the prompt and enforced, and each run uses a fresh, sandboxed session.

\begin{figure}[t]
\centering
\includegraphics[width=0.95\linewidth]{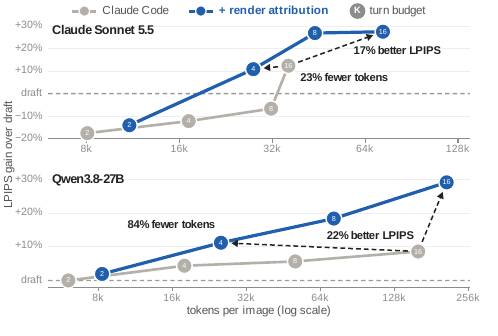}
\caption{\textbf{Attribution tools improve agentic editing.} LPIPS gain over each model's own draft (higher is better) against tokens per image, for Claude Sonnet 5.5 (top) and Qwen3.8-27B (bottom) on 100 VFIG-Bench images. Numbers in circles are turn budgets. Both settings use Claude Code; only one has attribution tools (\cref{sec:tools}).}
\label{fig:agent}
\end{figure}

\paragraph{Attribution tools improve accuracy and efficiency.}
\cref{fig:agent} shows improvements for both models. Sonnet's drafts are already close to the reference (LPIPS 4.7), yet attribution tools reduce LPIPS by 17--32\% at every budget of four or more turns. Four turns nearly match the best run of Claude Code alone with 23\% fewer tokens, while eight turns achieve 17\% lower LPIPS. With standard tools, Sonnet sometimes exhausts its turn budget right after an edit, before verifying it, and can finish worse than its initial draft; our tools instead provide fixes verified by rendering before the agent receives them. Qwen3.8-27B also benefits, with 7--22\% lower LPIPS at four or more turns; four turns with attribution surpass sixteen without it using 84\% fewer tokens. Without attribution, Qwen spends much of its budget writing analysis scripts (14 shell calls per image at 16 turns) and rarely edits. With attribution, it receives the faulty element, its code line, and a suggested fix, making eight edits per image.

\subsection{Code Structure and Editability}
\label{sec:code}

\paragraph{Setup.}
\cref{tab:code} compares GRPO and RA-GRPO under two training rewards, with an ablation of structure credit. All variants share the start model and training budget.

\paragraph{Metrics.}
We evaluate code quality in three ways. \emph{Structure kept} measures whether reference groups, containment relations, and shared fill colors are preserved as a single code handle controlling exactly the corresponding elements~\cite{tang2026vectorharness}. \emph{Edit cost} measures the minimum number of code changes needed to perform an edit, verified by rendering. We report the reference cost divided by the generated cost, capped at one (higher is better). We test moving groups, recoloring shared styles, and deleting, scaling, or restyling elements; the last three are unseen during reward training. \emph{Agent edits} measures the success rate of a fixed agent (Qwen3.8-27B in Claude Code) following natural-language instructions that name only visible objects, without unintended visual changes.

\paragraph{Structure credit improves code structure and \mbox{editability}.}
\cref{tab:code} separates the effects of reward design and credit assignment. Comparing the two GRPO rows shows that adding code quality to the reward improves structure retention and edit cost. With the appearance reward alone, element credit improves appearance but keeps less structure than GRPO (shared fill 26.6 vs.~37.8), which structure credit addresses. Under the same code-aware reward, adding structure credit to RA-GRPO raises group retention from 38.4\% to 53.2\%, containment from 53.6\% to 80.2\%, and unseen edit cost from 85.8 to 92.0. Rewarding code quality alone is therefore not enough. Structural feedback must also reach the responsible code.

\section{Conclusion}
\label{sec:conclusion}

Image-to-code has a correspondence that general generation lacks: every rendered element comes from known code. Render attribution recovers this correspondence and turns a single image-level score into element-level feedback on that code. In training, the feedback becomes credit for each element's own tokens, which improves on GRPO with the same reward on every benchmark we tested in SVG, TikZ and HTML at almost no cost. With a code-aware reward, the same mechanism preserves the target's structure and yields the most editable programs. At inference, the feedback becomes tools that let a coding agent find and fix the responsible code in a fraction of the turns. Any program whose output is rendered can be traced in the same way, as long as the renderer can tell which piece of code painted each pixel. Plotting code, CAD models, 3D scenes and slides all meet this condition, and we hope that render attribution helps models learn from and edit visual programs well beyond the domains studied here.

\section*{Acknowledgments}
We thank Lin Long and Zhanpeng Luo for their helpful feedback on drafts of this paper.

\section*{LLM Usage Statement}
During the preparation of this work, the authors used Claude Code to assist with grammar polishing, code debugging, and literature organization. The authors reviewed, verified, and edited all model-assisted content and take full responsibility for the final text and scientific claims.

{\small
\bibliographystyle{ieeenat_fullname}
\bibliography{main}
}

\section*{Appendix}
\appendix
\crefalias{section}{appendix}\crefalias{subsection}{appendix}
\renewcommand{\floatpagefraction}{0.85}

This appendix gives what is needed to check and reproduce the paper. It explains render attribution (\cref{app:method}) and RA-GRPO (\cref{app:alg}) in full detail, measures how reliable the attribution is (\cref{app:matchacc}), lists every training and evaluation setting (\cref{app:setup}), breaks down the cost (\cref{app:cost}), and adds the agent setup (\cref{app:agent}) and more qualitative results (\cref{app:qual}). The \href{\coderepo}{code} implements everything described here, and the \href{\projectpage}{\textbf{project page}} lets the reader explore real samples interactively.

\section{Render attribution in detail}\label{app:method}
Render attribution has three steps (\cref{sec:trace,sec:score}). It traces each pixel of the render $\hat x$ to the code that drew it, matches the rendered elements $\hat e$ to the elements $e$ of the reference image $x$, and scores each matched pair. This section gives the details of each step, then checks how reliable they are. In training, $x$ is the render of a source program $y^\star$, whose elements serve as the reference elements.

\subsection{Tracing pixels to code}\label{app:lang}
This step builds the id render of \cref{sec:trace}, an image that records for each pixel which part of the program painted it. We redraw the program with every drawing unit in its own color, so the color of a pixel names the unit. SVG, TikZ and HTML all describe a picture as code, but they split it into parts differently, so what counts as one unit depends on the language. Take a box with a label inside, \fbox{\scriptsize Encoder}, as an example:
\begin{center}\scriptsize
\setlength{\tabcolsep}{0pt}
\begin{tabular}{@{}l@{\hspace{8pt}}l@{\hspace{10pt}}r@{}}
\toprule
SVG  & \texttt{<rect width="80" height="30"/>} & \multirow{2}{*}{2 units} \\
     & \texttt{<text x="9" y="20">Encoder</text>} & \\
\addlinespace[2pt]
TikZ & \texttt{\textbackslash node[draw] \{Encoder\};} & 1 unit \\
\addlinespace[2pt]
HTML & \texttt{<div style="border:solid">Encoder</div>} & 1 unit \\
\bottomrule
\end{tabular}
\end{center}
In SVG, every element that paints, such as a \texttt{rect}, \texttt{path} or \texttt{text}, is one unit, so the box and its label are two units. In TikZ, a node is a shape together with its text, so one \texttt{\textbackslash node} statement draws both and is one unit. In HTML, the text belongs to the block (\texttt{div}) that holds it, so the two are again one unit. TikZ compiles to PDF, where shapes cannot be recolored one by one, so we instead insert an invisible colored marker before each statement and give the PDF content that follows to that statement. Definitions that paint nothing by themselves, such as SVG groups and markers, TikZ styles and CSS rules, receive the credit of the elements that use them. Everything after the id render is the same for all three languages.

The id render is easiest to understand by example. On the project page (Render Attribution, step 1), hovering over any element of a real model output highlights it in the id render and in the code that drew it, for SVG, TikZ and HTML. \texttt{ragrpo/trace/} computes the id render for any SVG, TikZ or HTML program.

\subsection{Matching and scoring elements}\label{app:match}
Matching decides which reference element each rendered element is compared with, and so where its credit goes (\cref{sec:score}). The code is in \texttt{ragrpo/match.py} and \texttt{ragrpo/score.py}.

\paragraph{Distance between elements.} A box drawn a few pixels off may not overlap the reference box at all, but it is still a close match. We therefore use the symmetric Chamfer distance between the pixels of the two elements,
\[
d(e,\hat e)=\tfrac12\Big(\operatorname*{mean}_{p\in e}\min_{q\in \hat e}\lVert p-q\rVert+\operatorname*{mean}_{q\in \hat e}\min_{p\in e}\lVert p-q\rVert\Big),
\]
which grows smoothly with the offset. It uses up to 120 evenly spaced pixels per element (150 in TikZ and HTML), which describe its shape while keeping matching fast. Matching pairs each $e$ with at most one rendered element $m(e)$ by the similarity $\mathrm{sim}(e,\hat e)=\exp(-d(e,\hat e)^2/2\tau^2)$, with $\tau$ equal to 3\% of the image diagonal. Pairs whose centroids are farther apart than $6\tau$ plus half the larger element are skipped to save time.

\paragraph{Which elements can match.} A label inside a box should not stand in for the box, so in SVG text matches only text. In TikZ and HTML, one program may draw a box as a filled area and another as an outline, and a strict rule would leave such boxes unmatched. There, elements of different kinds (fill, stroke or text, by how the element is drawn) may still match, at a discount: $\mathrm{sim}$ is multiplied by 0.8 for a fill and a stroke, and by 0.6 for text and non-text, set by hand so that a match across kinds always counts less than one within a kind. Two texts are also multiplied by the similarity of their strings, so a label in the right place with the wrong words is not a full match.

\paragraph{Scoring a matched pair.} The score of a reference element is $s_e=\tfrac12(a_e+g_e)$, the mean of an appearance term $a_e$ and a geometry term $g_e$, with $g_e=0$ if $e$ is unmatched. The two terms check different things. The appearance term compares the pixels where the reference element is, so it sees that an element is wrong but not how far off it is: a thin line shifted by 3\,px and one shifted by 50\,px look equally wrong there. The geometry term compares the element with its matched partner, measures how far off it is in position and size, and ignores color, so a recolored element in the right place fails only the appearance term. Using either term alone is worse than their mean (\cref{tab:ablfull}). The geometry term should give a near miss more credit than a far one, behave the same for small and large elements, and need no tuning for each language. The tolerant Dice score
\[
\mathrm{Dice}_t(e,\hat e)=\frac{|e_{\le t}|+|\hat e_{\le t}|}{|e|+|\hat e|},
\]
counts the pixels of each element that lie within $t$ of the other ($e_{\le t}$). At $t=0$ it is the usual Dice, and a larger $t$ forgives a larger offset. $g_e$ is the mean of $\mathrm{Dice}_t\big(e,m(e)\big)$ over $t\in T=\{0,1,2,4,\dots,64\}$\,px, defined at $512\times512$ and scaled with the image diagonal. For text, $g_e$ is also multiplied by string similarity. The appearance term $a_e=1-\mathrm{LPIPS}_e$ should judge each element by its own pixels. It averages a spatial LPIPS map over the pixels of $e$ and reads only the first two VGG layers, whose receptive field is at most 14\,px, so the error of one element barely reaches its neighbors (\cref{app:matchacc}). Steps 2--3 of Render Attribution on the project page shows the matches and element scores of real samples, for SVG, TikZ and HTML.

\paragraph{Choosing the tolerances.} We average over $T$ so that the geometry term covers offsets at every scale, from 1 to 64\,px, without tuning a tolerance for each language.
To check this choice, we take 150 training images per language with eight samples each, rank the samples by mean element score and count the pairs ordered as by a judge (0.5 is chance). The judge adds the DreamSim and DINO scores, each standardized over the eight samples. They are the two semantic metrics of the ablation table (\cref{tab:ablation}).
The best single tolerance differs by language, from 4\,px in SVG to 32\,px in HTML, while the mean over $T$ is tied with the best in every language (paired bootstrap over images, \cref{tab:design}).

\begin{table}[t]
\centering
\footnotesize
\begin{tabular}{@{}l ccc@{}}
\toprule
Geometry term & SVG & TikZ & HTML \\
\midrule
$\mathrm{Dice}_t$, $t=0$ & 61.7 & 58.3 & 63.4 \\
$t=4$ & \textbf{62.5} & 58.5 & 62.9 \\
$t=8$ & 62.2 & 59.7 & 62.6 \\
$t=32$ & 60.9 & 58.8 & \textbf{64.5} \\
mean over $T$ & 62.2 & \textbf{60.0} & 64.2 \\
\bottomrule
\end{tabular}
\caption{\textbf{Tolerances of the geometry term.} The mean over $T$ is tied with the best single tolerance in every language. Share of sample pairs ($\times$100, 50 is chance) that the element score orders as DreamSim and DINO do, on 150 training images per language with eight samples each.}
\label{tab:design}
\end{table}

\subsection{How reliable is the attribution?}\label{app:matchacc}
Credit is only useful if it reaches the right code. We check the three places where it could fail: a pixel traced to the wrong unit, an element matched to the wrong partner, and the error of one element leaking into the score of another.

\paragraph{Tracing.} We render each drawing unit alone, with all other units hidden, and call the topmost unit that inks a pixel its true owner. On the outputs of our trained models, the id render names the true owner for 82\% of ink pixels in SVG, 89\% in TikZ and 95\% in HTML, and for 94--99\% of pixels inside an element (\cref{tab:idacc}), so element credit reaches the code that drew the element. Almost all errors lie within 1\,px of an element's edge. SVG text and thin lines are the weakest case, because the id render is not antialiased and their outline shifts by about a pixel.

\begin{table}[t]
\centering
\footnotesize
\setlength{\tabcolsep}{5pt}
\begin{tabular}{@{}lccc@{}}
\toprule
 & SVG & TikZ & HTML \\
\midrule
Programs & 150 & 93 & 61 \\
All ink pixels & 82.2 & 89.0 & 95.3 \\
\midrule
\multicolumn{4}{@{}l}{\textit{By location}} \\
Inside an element & 95.1 & 93.8 & 98.7 \\
Within 1\,px of an edge & 60.2 & 82.4 & 84.7 \\
\midrule
\multicolumn{4}{@{}l}{\textit{By element kind}} \\
Shapes & 92.6 & 90.2 & 96.4 \\
Text & 45.7 & 93.3 & 92.6 \\
Lines and arrows & 37.6 & 83.1 & 76.1 \\
\bottomrule
\end{tabular}
\caption{\textbf{Tracing accuracy.} Almost all errors lie within 1\,px of an edge, mostly on SVG text and thin lines. Share of ink pixels (\%) whose id is the true owner, on test outputs of the trained models.}
\label{tab:idacc}
\end{table}

\paragraph{Matching.} We shift every element of $y^\star$ by a known distance in a random direction, optionally delete 20\% of them, render, and match back to the original. Matching recovers over 91\% of the true pairs up to a shift of $\tau/2$ and still 77--80\% at a shift of $\tau$ (\cref{tab:matchacc}), so near misses of the size that $\tau=3\%$ allows keep their partner.

\begin{table}[t]
\centering
\footnotesize
\setlength{\tabcolsep}{3pt}
\begin{tabular}{@{}l ccccccc@{}}
\toprule
Shift ($\times\tau$) & 0.1 & 0.25 & 0.5 & 1 & 1.5 & 2 & 3 \\
\midrule
\multicolumn{8}{@{}l}{\textit{True pairs recovered}} \\
No element deleted & 99.3 & 97.6 & 92.5 & 79.5 & 63.1 & 46.1 & 25.4 \\
20\% deleted & 99.0 & 96.9 & 91.2 & 77.0 & 60.9 & 45.1 & 26.2 \\
\midrule
\multicolumn{8}{@{}l}{\textit{Deleted elements correctly left unmatched}} \\
20\% deleted & 94.1 & 92.4 & 85.1 & 70.2 & 61.1 & 52.9 & 42.9 \\
\bottomrule
\end{tabular}
\caption{\textbf{Matching accuracy.} Matching recovers over 91\% of the true pairs up to a shift of $\tau/2$, and deleting elements barely changes this. Every element of 200 VFIG-Bench programs is shifted by a known distance (\%).}
\label{tab:matchacc}
\end{table}

\paragraph{Appearance.} We edit one element of a VFIG-Bench reference program (shift, scale, recolor or delete) and leave every other pixel unchanged. A local appearance map should then lower only that element's score. With the first two VGG layers, 93\% of the error stays within 4\,px of the edited pixels, and an untouched neighbor loses about 1\% as much score as the edited element (\cref{tab:locality}). The full LPIPS map and LPIPS-Alex spread the error to neighbors and blame the wrong element more often, which would send credit to the wrong code. This is why the appearance term reads only the first two VGG layers.

\section{RA-GRPO in detail}\label{app:alg}
\Cref{sec:credit} defines RA-GRPO. \cref{alg:credit} gives the token advantages for one image, for which the policy draws $G$ samples $y^1,\dots,y^G$ with rewards $r_i$. Here $s_{ie}$ is the score of $e$ in $y^i$, $\mu_e$ and $\sigma_e$ are its mean and standard deviation over the samples, and $\lambda=0.5$, which weighs the program and element advantages equally. We fixed $\lambda$ in advance for all languages rather than tuning it, and \cref{tab:ablfull} shows the effect of $\lambda=1$. The paragraphs below explain each part, and \texttt{ragrpo/credit.py} implements it.

\begin{algorithm}[t]
\caption{RA-GRPO advantages for one image}
\label{alg:credit}
\small
\begin{algorithmic}[1]
\State $A_i\gets(r_i-\mathrm{mean}\,r)/\max(\mathrm{std}\,r,\,0.02)$ \Comment{GRPO}
\If{fewer than 4 samples render} \State \Return $A_{ik}=A_i$ \EndIf
\State $z_{ie}\gets(s_{ie}-\mu_e)/\max(\sigma_e,\epsilon)$ over rendered samples
\For{each token $k$ of each rendered $y^i$}
  \State $\bar z_{ik}\gets$ mean $z_{ie}$ over elements whose code holds $k$
  \State $A_{ik}\gets\mathrm{clip}\big((1-\lambda)A_i+\lambda\bar z_{ik},\,-2,\,2\big)$, or $A_i$ if no element holds $k$
\EndFor
\State scale all $A_{ik}$ by one factor so that $\sum|A_{ik}|=\sum|A_i|$
\State failed or truncated $y^i$: $A_i$ on the faulty part, 0 before
\end{algorithmic}
\end{algorithm}

\paragraph{Keeping advantages bounded.} When the samples of an image are nearly identical, standardizing would blow tiny differences up into large advantages. The floors 0.02 and $\epsilon$ prevent this. With fewer than four rendered samples there are too few to compare elements, so the image keeps GRPO's advantage. The clip stops any single token from dominating, and the final scaling keeps the total update the same size as GRPO's.

\paragraph{Programs that fail to render.} A program that fails to render has no elements, so element credit cannot reach it. Giving its negative advantage to every token would also punish the correct lines before the fault. Both GRPO and RA-GRPO therefore give its advantage only to the tokens from the line where parsing or compilation fails, and, for a program that hits the token limit, only to its second half.

\paragraph{Structure credit.} Structure credit (\cref{sec:credit,fig:struct}) scores whether related elements share one definition as in the reference. A relation is a definition of $y^\star$ that controls at least two elements: a group, marker or element used by id in SVG, a named style, scope or node in TikZ, or a CSS rule. For a relation $M$ and a definition $D$ of $y^i$ that controls the elements $U_D$,
\[
q_{iM}(D)=\frac{|m_i(M)\cap U_D|}{|M|+|U_D|-|m_i(M)\cap U_D|},
\]
where $m_i(M)$ are the matched members of $M$. The score is 1 when one definition controls exactly the matched members, lower when they are split or share a definition with other elements, and 0 when no definition holds any of them. Unlike plain Jaccard, using $|M|$ in the denominator counts unmatched members as missing, so a missing member and an extra one count alike. A score based on recall alone would give full credit to a root group that controls every element. We take the best definition $D^\star_{iM}$, standardize $q_{iM}$ over the $G$ samples with the floor $\epsilon$, and send the result to the tokens of $D^\star_{iM}$. On the project page, the reader can move one group in four samples that render the same image and see how their code decides what moves.

\paragraph{Code-aware reward.} The code-aware reward (\cref{sec:credit,sec:code}) adds two program-level terms on code quality. Rel is the F1 of relations kept, where a relation is kept if one definition of $y^i$ controls exactly the elements matched to its members. $E$ is the mean of two edit-cost ratios, for moving a group and recoloring a shared style. Each ratio is the fewest code changes needed in $y^\star$ divided by the fewest needed in $y^i$, capped at 1.

\paragraph{Shuffled-attribution control.} This control, the last row of the ablation table (\cref{tab:ablation}), tests whether the gain comes from sending each score to the right code. It keeps everything else fixed. In each sample, $z_{ie}$ is replaced by $z_{i\pi(e)}$, where $\pi$ is a random derangement of the sample's matched elements. Each sample receives the same set of values on the same set of tokens with the same final scaling, only attached to the wrong elements.

\paragraph{More ablations.} \cref{tab:ablfull} extends the ablation table (\cref{tab:ablation}) in two ways. It splits the element score into its two terms, and it repeats the ablations in TikZ and HTML. In SVG, an element score from geometry alone or from appearance alone is worse than their mean on every metric, although both still beat GRPO. Setting $\lambda=1$, so that element credit replaces the program advantage instead of adding to it, changes little in SVG, is worse in TikZ and better in HTML. In HTML, credit for shared definitions matters most. Without it, RA-GRPO is no better than GRPO, since one CSS rule styles many elements. The HTML differences come almost entirely from pages for which a model writes no usable page (GRPO 119 of 484, RA-GRPO 76, $\lambda=1$ 50). On the pages that both render, each variant is within one point of RA-GRPO in the Design2Code score. The shuffled control is clearly worse than RA-GRPO in SVG. In TikZ it is slightly worse and in HTML slightly better, both within the noise of one run.

\begin{table}[t]
\centering
\footnotesize
\setlength{\tabcolsep}{3pt}
\resizebox{0.92\linewidth}{!}{%
\begin{tabular}{@{}l ccc c cccc@{}}
\toprule
 & element & local & shared & & & & & \\
 & credit & fidelity & defs. & $\lambda$ & DreamSim$\uparrow$ & DINO$\uparrow$ & SSIM$\uparrow$ & LPIPS$\downarrow$ \\
\midrule
\multicolumn{9}{@{}l}{\textit{SVG, VFIG-Bench}} \\
GRPO & \xmark & \xmark & \xmark & -- & 88.6 & 91.2 & 74.8 & 20.6 \\
 & \cmark & \xmark & \xmark & 0.5 & 91.9 & \textbf{94.0} & 78.9 & 16.9 \\
 & \cmark & \cmark & \xmark & 0.5 & 90.2 & 91.9 & 74.4 & 18.6 \\
 & \cmark & \xmark & \cmark & 0.5 & 89.9 & 91.5 & 76.3 & 19.7 \\
 & \cmark & geom. & \cmark & 0.5 & 91.5 & 93.3 & 77.0 & 17.0 \\
 & \cmark & appear. & \cmark & 0.5 & 90.8 & 92.8 & 79.5 & 17.0 \\
 & \cmark & \cmark & \cmark & 1 & 91.7 & 93.2 & \textbf{80.5} & \textbf{15.8} \\
\ours & \cmark & \cmark & \cmark & 0.5 & \textbf{92.2} & 93.7 & 79.7 & 15.9 \\
\color{black!55}Shuffled & \color{black!55}\cmark & \color{black!55}\cmark & \color{black!55}\cmark & \color{black!55}0.5 & \color{black!55}90.1 & \color{black!55}92.8 & \color{black!55}71.4 & \color{black!55}22.7 \\
\midrule
\multicolumn{9}{@{}l}{\textit{TikZ, DaTikZ-v3}} \\
GRPO & \xmark & \xmark & \xmark & -- & 79.6 & 79.3 & 56.2 & 48.2 \\
 & \cmark & \cmark & \cmark & 1 & 81.5 & 81.1 & 56.7 & 46.2 \\
\ours & \cmark & \cmark & \cmark & 0.5 & \textbf{83.4} & \textbf{83.3} & \textbf{59.3} & \textbf{44.8} \\
\color{black!55}Shuffled & \color{black!55}\cmark & \color{black!55}\cmark & \color{black!55}\cmark & \color{black!55}0.5 & \color{black!55}82.3 & \color{black!55}82.1 & \color{black!55}58.2 & \color{black!55}45.3 \\
\midrule
\multicolumn{9}{@{}l}{\textit{HTML, Design2Code}} \\
GRPO & \xmark & \xmark & \xmark & -- & 72.0 & 73.7 & -- & -- \\
 & \cmark & \cmark & \xmark & 0.5 & 72.6 & 74.1 & -- & -- \\
 & \cmark & \cmark & \cmark & 1 & \textbf{80.7} & \textbf{84.1} & -- & -- \\
\ours & \cmark & \cmark & \cmark & 0.5 & 77.7 & 80.2 & -- & -- \\
\color{black!55}Shuffled & \color{black!55}\cmark & \color{black!55}\cmark & \color{black!55}\cmark & \color{black!55}0.5 & \color{black!55}79.1 & \color{black!55}82.2 & \color{black!55}-- & \color{black!55}-- \\
\bottomrule
\end{tabular}}
\caption{\textbf{Ablations in all three languages.} In SVG, the element score with both terms beats either term alone on every metric. Values $\times$100, appearance reward, same training budget per language. \emph{geom.}, \emph{appear.}: only that term is used. $\lambda$: weight of element credit in $A_{ik}$. Gray: shuffled attribution.}
\label{tab:ablfull}
\end{table}

\section{Training and evaluation settings}\label{app:setup}
\begin{table}[t]
\centering
\footnotesize
\setlength{\tabcolsep}{4pt}
\resizebox{0.92\linewidth}{!}{\begin{tabular}{@{}lccc@{}}
\toprule
Appearance map & \makecell{Error farther\\than 4\,px}$\downarrow$ & \makecell{Neighbor loss /\\element loss}$\downarrow$ & \makecell{Edited element\\blamed most}$\uparrow$ \\
\midrule
LPIPS-VGG, layers 1--2 (ours) & \textbf{6.9} & \textbf{0.9} & \textbf{94.0} \\
LPIPS-VGG, all layers & 44.9 & 10.7 & 92.8 \\
LPIPS-Alex & 75.3 & 31.0 & 84.2 \\
\bottomrule
\end{tabular}}
\caption{\textbf{Locality of the appearance term.} With the first two VGG layers, the error of an edited element stays on that element. 3,759 single-element edits on 200 VFIG-Bench programs (\%). Neighbors are untouched elements within 8\,px.}
\label{tab:locality}
\end{table}
The experiments (\cref{sec:training_setup}) compare GRPO and RA-GRPO under identical conditions. In each language both run from one configuration file that differs only in the credit flag (\cref{tab:hparams}). They share the seed, so both see the same images in the same order, and both are evaluated at the last step with greedy decoding. Each language uses one learning rate for both methods, so neither method is tuned on its own. No public 4B model writes HTML, so we fine-tune Qwen3-VL-4B on 44k WebSight pages (Qwen3-VL-4B-SFT) as the start model of both.

\begin{table}[t]
\centering
\footnotesize
\setlength{\tabcolsep}{4pt}
\resizebox{0.92\linewidth}{!}{\begin{tabular}{@{}lccc@{}}
\toprule
 & SVG & TikZ & HTML \\
\midrule
Start model & VFIG-4B & SciTikZer-4B & Qwen3-VL-4B-SFT \\
Training images & 2,906 & 3,094 & 2,908 \\
Steps & 150 & 200 & 300 \\
Images per step & 8 & 16 & 16 \\
Samples per image $G$ & 8 & 8 & 8 \\
Temperature / top-$p$ & 0.8 / 0.95 & 0.8 / 0.95 & 0.8 / 0.95 \\
Max new tokens & 6144 & 4096 & 4096 \\
Learning rate & $5\times10^{-5}$ & $7.5\times10^{-6}$ & $1.5\times10^{-5}$ \\
LoRA rank / $\alpha$ & 32 / 64 & 32 / 64 & 32 / 64 \\
KL start / target / floor & .05 / .02 / .01 & .05 / .02 / .05 & .05 / .02 / .05 \\
Seed & 7 & 17 & 17 \\
\midrule
$\lambda$ / $\epsilon$ / $\tau$ & \multicolumn{3}{c}{0.5 / 0.05 / 3\% of the diagonal} \\
\midrule
Test sets & \makecell{VFIG-Bench 200\\VFIG-OOD 198\\Emoji 200} & \makecell{DaTikZ-v3\\519} & \makecell{Design2Code\\484} \\
\bottomrule
\end{tabular}}
\caption{\textbf{Training settings.} GRPO and RA-GRPO use the same settings. LoRA covers all linear layers of the language model, with one AdamW update per step and the gradient norm clipped to 1. The KL coefficient doubles above 1.5$\times$ the target and halves below target/1.5, never below the floor.}
\label{tab:hparams}
\end{table}

\paragraph{Prompts.} Every model receives the reference image and one instruction. SVG: ``Generate the SVG code for this image. The image is $W$x$H$ pixels; use viewBox="0 0 $W$ $H$".'' TikZ: ``Generate precise, well-structured TikZ/LaTeX code to faithfully recreate the image. The code must be complete and compilable.'' HTML: ``Generate the complete HTML document (with inline CSS) that reproduces this webpage screenshot. The page is $W$ pixels wide.'' Training and evaluation use the same prompts.

\paragraph{Evaluation protocol.} Programs that fail to render are kept in every metric, so the scores also reflect how often a model renders. A program that fails to render gets SSIM 0, a fixed LPIPS of 0.733, and a blank image for the other metrics. Test decoding is greedy, with the token limits of \cref{tab:hparams} except for HTML, where a reply may use 8192 tokens, and with a repetition penalty of 1.05 for TikZ. Proprietary models get the same prompt and token limit as the open models. StarVector-8B uses its official 16k-token limit.

\paragraph{Code metrics.} The code structure experiment (\cref{sec:code}) asks whether the code is easy to edit, not only whether it looks right. It uses the 200 VFIG-Bench SVG programs (\texttt{eval/code\_structure.py}). \emph{Structure kept}~\cite{tang2026vectorharness}: a reference group, containment or shared fill counts as kept if one definition controls exactly its matched members. \emph{Edit cost}: for five edits taken from the reference (move a group, recolor a shared style, delete, scale or restyle one element), we find the fewest code changes that perform the edit, check them by rendering, and score $\min(1,c_{\mathrm{ref}}/c)$. \emph{Agent edits}: 100 tasks on 67 images in five families, with instructions that name only visible things. The agent is Qwen3.8-27B in Claude Code with a render tool and 6 turns. An edit succeeds if the target matches the intended render and nothing else changes. This check is right on 99.3--99.7\% of hand-made correct, missing, wrong-target, half-done and side-effect edits.

\paragraph{IR4RL baseline.} IR4RL~\cite{kaduri2026ir4rl}, the TikZ baseline of \cref{sec:gen}, also assigns credit within a program, but along generation steps rather than to elements. We reimplement it following its paper (\texttt{baselines/ir4rl/}). A prefix ends after each drawing statement and is completed into a valid document. Each prefix is scored by Self-Sim with the DeTikZify-v2 encoder, and the token advantage is $A_i+\alpha A^{\mathrm{proc}}_k$ with $\alpha=10$ and decay 0.9. A blank render scores $-1$ as in its paper. We crop every prefix to the final program's bounding box, a detail the paper leaves open, so that a short prefix is not enlarged to fill the canvas. This choice favors IR4RL. All other settings are those of TikZ in \cref{tab:hparams}. \Cref{tab:main_tikz} reports IR4RL after 200 steps, as for the other methods. \cref{tab:ir4rl} adds two earlier checkpoints: step 110, which takes as long to train as 200 steps of RA-GRPO, and step 150, the best IR4RL checkpoint on the test set. RA-GRPO is better than all of them on every metric.

\begin{table}[t]
\centering
\footnotesize
\setlength{\tabcolsep}{3pt}
\begin{tabular}{@{}lcccc@{}}
\toprule
Model, step & DreamSim$\uparrow$ & LPIPS$\downarrow$ & SSIM$\uparrow$ & Compile \\
\midrule
GRPO, 200 & 79.6 & 48.2 & 56.2 & 92.1 \\
IR4RL, 110 (eq.\ time) & 80.7 & 48.1 & 56.5 & 94.0 \\
IR4RL, 150 (best) & 81.5 & 46.9 & 57.1 & 94.0 \\
IR4RL, 200 & 80.0 & 48.4 & 56.3 & 93.3 \\
RA-GRPO, 200 & \textbf{83.4} & \textbf{44.8} & \textbf{59.3} & \textbf{96.1} \\
\bottomrule
\end{tabular}
\caption{\textbf{IR4RL checkpoints.} RA-GRPO beats every IR4RL checkpoint on every metric. DaTikZ-v3 test, 519 images, values $\times$100, Compile in \%.}
\label{tab:ir4rl}
\end{table}

\section{Cost}\label{app:cost}
This section expands the training cost table (\cref{tab:traincost}) to every component, adds IR4RL, and gives the cost of the agent tools (\cref{sec:agent}).

\paragraph{Training.} \cref{tab:cost} breaks down one training step. GRPO already needs the render, the id render and the matching for the matching $F_1$ in its reward, so RA-GRPO adds only the element scores and the credit routing, at most 64\,ms of CPU time per program. Compared with a GRPO whose reward is LPIPS alone, render attribution also adds the id render and the matching (first row of \cref{tab:cost}). Its appearance map takes about 3\,ms of GPU time per sample. As a result, a step takes about as long as a GRPO step, and a full run uses the same GPU hours. IR4RL renders every prefix of a program, a median of 22 renders and 15\,s of CPU time per TikZ program, which makes its steps 1.8 times longer than ours. Step times also depend on how long the sampled programs are, so a raw difference, such as 161 against 153\,s in TikZ, mostly reflects program length. The extra time in \cref{tab:traincost} is the cost of the credit computation per step, estimated after accounting for the number of generated tokens.

\begin{table}[t]
\centering
\footnotesize
\setlength{\tabcolsep}{4pt}
\begin{tabular}{@{}lccc@{}}
\toprule
 & SVG & TikZ & HTML \\
\midrule
\multicolumn{4}{@{}l}{\emph{CPU ms per program, median of 256}} \\
Render, id render, matching (both) & 339 & 1737 & 198 \\
Element scores, credit (RA-GRPO) & 64 & 23 & 10 \\
Prefix renders (IR4RL) & -- & 15160 & -- \\
\midrule
\multicolumn{4}{@{}l}{\emph{Seconds per training step}} \\
GRPO & 329 & 161 & 86 \\
RA-GRPO & 328 & 153 & 87 \\
IR4RL & -- & 277 & -- \\
\midrule
\multicolumn{4}{@{}l}{\emph{GPU hours per run}} \\
GRPO & 27.4 & 17.9 & 14.4 \\
RA-GRPO & 27.3 & 17.0 & 14.4 \\
\bottomrule
\end{tabular}
\caption{\textbf{Training cost.} RA-GRPO costs the same as GRPO, since generating samples takes most of each step. Means over full runs, each on two RTX PRO 6000 GPUs.}
\label{tab:cost}
\end{table}

\paragraph{Agent tools.} The attribution tools run on the CPU. On one thread, \texttt{fit} takes under 1\,s per element and a full \texttt{findings} pass 18\,s (median). The token cost of each agent run is in \cref{tab:agent}.

\section{Attribution tools for coding agents}\label{app:agent}
The agent experiment (\cref{sec:agent}) gives the attribution tools of \cref{sec:tools} to Claude Code, which iteratively edits a draft program over several turns so that its render matches the input figure. This section gives the prompt, explains how the tools find elements without a source program, and lists the numbers behind the agent figure (\cref{fig:agent}). The tools and the agent runner are in \texttt{agent/} of the code, and the project page replays logged runs with and without the tools, including the run in \cref{fig:findings,fig:agentex}.

\begin{figure}[t]
\centering
\fbox{\begin{minipage}{0.96\linewidth}
\scriptsize\raggedright
Files in the current directory: \texttt{input.png}, a raster figure ($W\times H$ px), and \texttt{program.svg}, an SVG program that is meant to reproduce \texttt{input.png} exactly.\\[2pt]
Task: edit \texttt{program.svg} so that its rendering matches \texttt{input.png} as closely as possible.\\
-- The scorer renders \texttt{program.svg} with its root viewBox forced to "0 0 $W$ $H$", so SVG user units = \texttt{input.png} pixels.\\
-- Keep the code clean and editable: native SVG elements (text, rect, line, polyline, polygon, ellipse, path), keep the existing structure, classes and grouping where they are right; no \texttt{<image>}, no raster data, no pixel tracing.\\
-- Only the final \texttt{program.svg} in this directory is scored. Stop when you cannot improve it further.\\
-- Your number of turns is limited ($K$ turns); batch several actions per turn where you can.\\
-- Make concrete edits to \texttt{program.svg} early; you can refine afterwards.\\[2pt]
Tools: all Claude Code tools (Bash, Read, Write, Edit, Glob, Grep, TodoWrite, Task). \texttt{python} has numpy, PIL, scipy, scikit-image, opencv, cairosvg, lxml, torch and lpips, so you can write your own rendering, measurement and comparison scripts. MCP tools: \texttt{render} (renders exactly as the scorer does), \texttt{compare} (input | render side by side), \texttt{pixel\_diff} (heatmap, difference boxes, LPIPS).\\[2pt]
\textcolor{cvprblue}{Also the attribution tools, which read an id render of program.svg and know which element and code line drew each pixel. Use them to decide what to edit:\\
-- \texttt{findings}: call it first, and again after each batch of edits. It lists the wrong elements, ranked by error, each with its code line, measured values and, where possible, an edit already verified by rendering.\\
-- \texttt{who\_draws}$(x,y)$: for a spot you see in compare or pixel\_diff, which element and code line drew it.\\
-- \texttt{fit}(line): before changing an element's position, size or colour, its values measured in input.png.\\
They only report; make every change yourself with Edit. compare and pixel\_diff also append the current findings, so every check of the render shows them.}
\end{minipage}}
\caption{\textbf{Agent prompt for iterative editing.} The full text the agent receives at the start of a run, together with its own draft \texttt{program.svg}. Blue: added in the setting with attribution tools. $W\times H$ is the image size and $K$ the number of turns.
}
\label{fig:prompt}
\end{figure}

\begin{table}[t]
\centering
\setlength{\tabcolsep}{2.5pt}
\resizebox{0.92\linewidth}{!}{\begin{tabular}{@{}cl ccccc@{}}
\toprule
Turns & Tools & LPIPS$\downarrow$ & DreamSim$\uparrow$ & SSIM$\uparrow$ & Better / worse & Tokens \\
\midrule
\multicolumn{7}{@{}l}{\emph{Claude Sonnet 5.5}} \\
-- & draft & 4.72 & 97.7 & 92.7 & -- & -- \\
\multirow{2}{*}{2} & Claude Code & 5.55 & 97.6 & 92.2 & 30\% / 33\% & 8.0k \\
 & + render attribution & \textbf{5.38} & 97.1 & 92.7 & 65\% / 16\% & 11.0k \\
\multirow{2}{*}{4} & Claude Code & 5.29 & 97.7 & 92.6 & 45\% / 22\% & 17.1k \\
 & + render attribution & \textbf{4.20} & 98.1 & 94.2 & 71\% / 12\% & 27.8k \\
\multirow{2}{*}{8} & Claude Code & 5.03 & 97.2 & 92.3 & 48\% / 15\% & 31.7k \\
 & + render attribution & \textbf{3.44} & 98.3 & 94.9 & 80\% / 8\% & 44.0k \\
\multirow{2}{*}{16} & Claude Code & 4.13 & 98.1 & 93.5 & 53\% / 9\% & 36.1k \\
 & + render attribution & \textbf{3.41} & 98.3 & 95.0 & 84\% / 5\% & 73.1k \\
\midrule
\multicolumn{7}{@{}l}{\emph{Qwen3.8-27B}} \\
-- & draft & 28.22 & 87.8 & 67.8 & -- & -- \\
\multirow{2}{*}{2} & Claude Code & 28.22 & 87.8 & 67.8 & 0\% / 0\% & 6.0k \\
 & + render attribution & \textbf{27.67} & 88.1 & 68.8 & 11\% / 1\% & 8.3k \\
\multirow{2}{*}{4} & Claude Code & 26.98 & 89.1 & 69.6 & 2\% / 2\% & 17.9k \\
 & + render attribution & \textbf{25.06} & 89.3 & 72.3 & 36\% / 1\% & 25.2k \\
\multirow{2}{*}{8} & Claude Code & 26.63 & 89.3 & 70.0 & 6\% / 0\% & 50.6k \\
 & + render attribution & \textbf{23.03} & 90.1 & 75.5 & 51\% / 1\% & 72.6k \\
\multirow{2}{*}{16} & Claude Code & 25.79 & 89.4 & 70.9 & 14\% / 4\% & 160.1k \\
 & + render attribution & \textbf{20.00} & 91.4 & 78.9 & 68\% / 1\% & 209.0k \\
\bottomrule
\end{tabular}}
\caption{\textbf{Agent results by turn budget.} With attribution tools, both agents end with lower LPIPS at every budget and improve more images. 100 VFIG-Bench images, each agent from its own draft, values $\times$100. Better / worse: share of images whose LPIPS ends more than 0.2 below / above the draft. Tokens per image.}
\label{tab:agent}
\end{table}
\paragraph{How the tools work.} Beyond the element and code line that drew a pixel, \texttt{who\_draws} returns the code sites that set the element's fill, stroke and font size, such as an attribute, a CSS rule or an inherited group value. \texttt{fit} reports its values as native attributes, ready to paste. \cref{alg:findings} gives \texttt{findings}, and \cref{fig:findings} shows a real report.

\begin{algorithm}[t]
\caption{\texttt{findings}, given the reference $x$ and the agent's program $y$}
\label{alg:findings}
\small
\begin{algorithmic}[1]
\State reference regions $\gets$ color regions and text lines of $x$
\State render $y$ with its id render, and match its elements to the regions
\Statex \hspace{\algorithmicindent}(Chamfer matching with $\tau$ as in \cref{app:match})
\State list problems: misplaced, miscolored, missing, extra or split elements
\For{each problem, largest pixel error first}
  \State propose edits: move or resize (\texttt{fit}), recolor, stroke width,
  \Statex \hspace{\algorithmicindent}font size, delete, add a native shape, merge pieces
  \State apply each edit to a copy of $y$ and render it
  \State keep it as \emph{verified} if the element's error drops, the
  \Statex \hspace{\algorithmicindent}total pixel error and LPIPS do not rise, no other
  \Statex \hspace{\algorithmicindent}element changes and no connector detaches
\EndFor
\State \Return verified edits as exact text replacements, then the
\Statex \hspace{\algorithmicindent}remaining problems with their code lines and measurements
\end{algorithmic}
\end{algorithm}

\begin{figure}[t]
\centering
\fbox{\begin{minipage}{0.96\linewidth}
\scriptsize\raggedright\ttfamily
31 findings on the current program, verified ready edits first, then largest pixel error (numbers are measured from input.png: estimates, check the image):\\[2pt]
1. [position/size, verified] set line 31 <rect>: x 380->420, y 195->170, width 140->128, height 90->70, rx 8->7 (verified dLPIPS -0.0261)\\
\ \ ready edit: [\{"old": "<rect x=\textbackslash"380\textbackslash" y=\textbackslash"195\textbackslash" width=\textbackslash"140\textbackslash" height=\textbackslash"90\textbackslash" rx=\textbackslash"8\textbackslash" />", "new": "<rect x=\textbackslash"420\textbackslash" y=\textbackslash"170\textbackslash" width=\textbackslash"128\textbackslash" height=\textbackslash"70\textbackslash" rx=\textbackslash"7\textbackslash" />"\}]\\[2pt]
2. [position/size, verified] set line 32 <rect>: x 180->190, y 195->170, width 145->140, height 90->75 [+ end points of 1 attached connector(s) (lines 23) moved with it, so they stay attached] (verified dLPIPS -0.0475)\\
\ \ ready edit: \dots\\[2pt]
\dots
\end{minipage}}
\caption{\textbf{A real \texttt{findings} report}, the first call of the Qwen3.8-27B run with attribution tools that the project page replays (shortened). Each item names the code line, the measured values and an edit already checked by rendering.}
\label{fig:findings}
\end{figure}

\begin{figure}[t]
\centering
\setlength{\fboxsep}{0pt}\small
\fcolorbox{black!15}{white}{\includegraphics[width=0.78\linewidth]{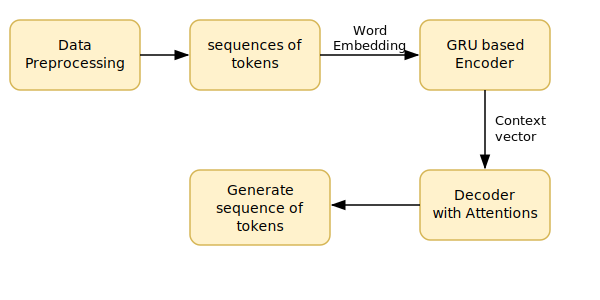}}\\[1pt]
Reference\\[4pt]
\fcolorbox{black!15}{white}{\includegraphics[width=0.78\linewidth]{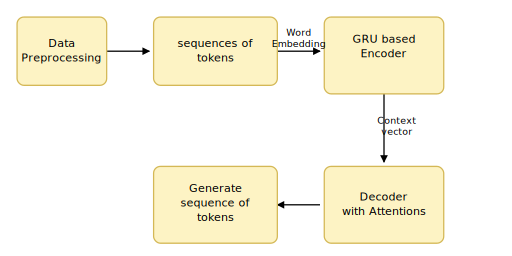}}\\[1pt]
Draft, unchanged by Claude Code in 16 turns (42.9)\\[4pt]
\fcolorbox{black!15}{white}{\includegraphics[width=0.78\linewidth]{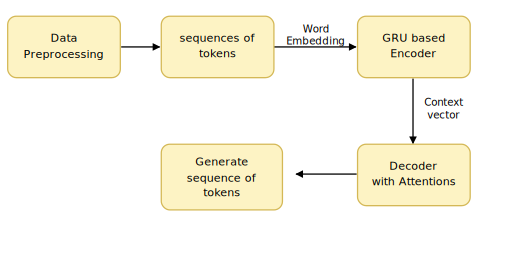}}\\[1pt]
Claude Code + render attribution, 16 turns (6.9)
\caption{\textbf{An agent example}, the Qwen3.8-27B run whose first \texttt{findings} report is in \cref{fig:findings} and which the project page replays. With the attribution tools, the agent moves and resizes the boxes to match the reference. In parentheses: LPIPS $\times$100.}
\label{fig:agentex}
\end{figure}

\paragraph{Setup.} \cref{fig:prompt} gives the prompt. Each run starts Claude Code in a fresh directory that holds only \texttt{input.png} and \texttt{program.svg}, with a fresh home and configuration, web tools off, at most 16k output tokens per call, and a 30-minute limit. Qwen3.8-27B is served with vLLM.

\begin{figure*}[p]
\centering
\includegraphics[width=\textwidth,height=0.9\textheight,keepaspectratio]{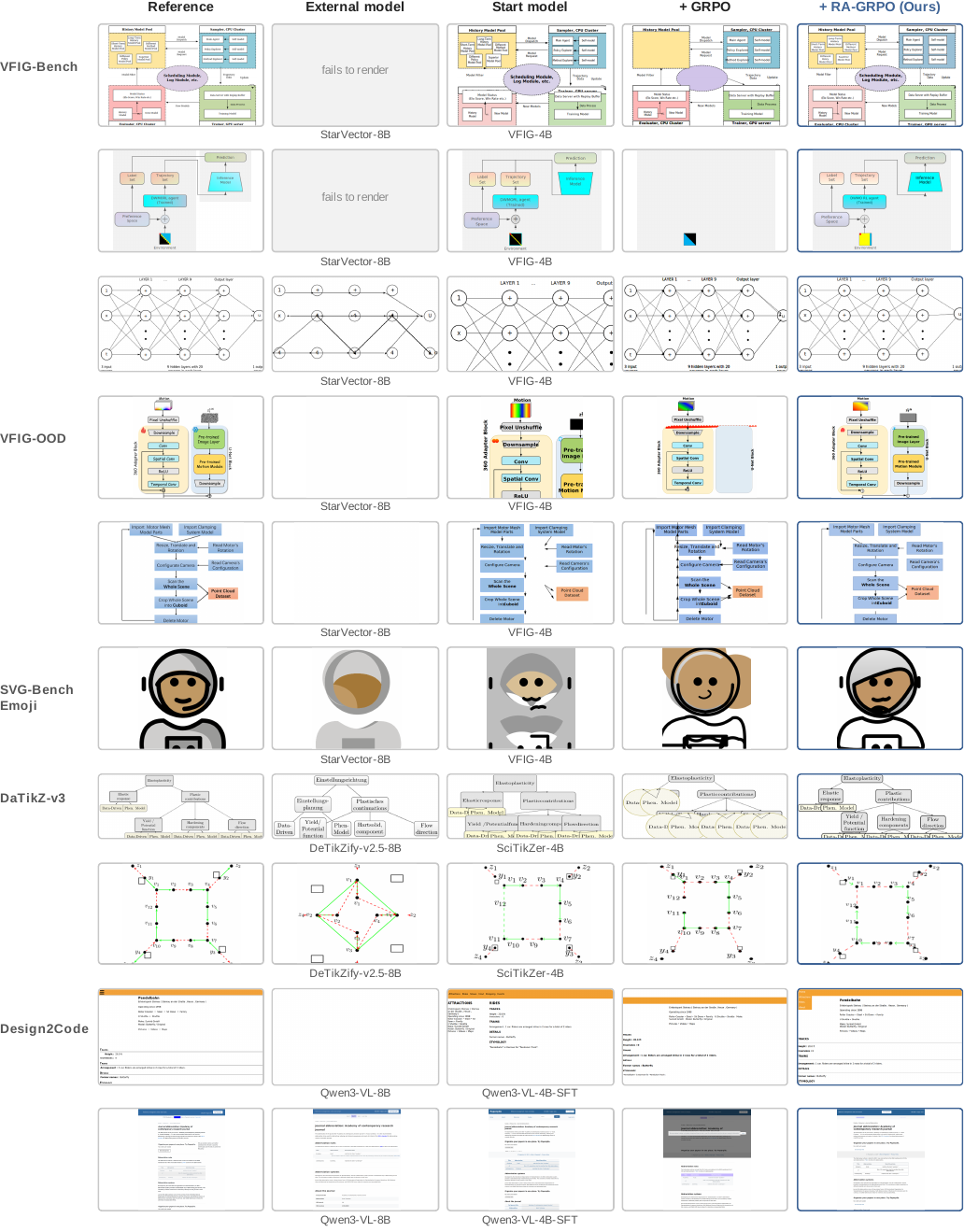}
\caption{\textbf{More qualitative examples} from the five benchmarks, columns as in \cref{fig:qual}. VFIG-OOD and SVG-Bench Emoji differ from the training data, and our SVG models never see an emoji. Gray cells fail to render, and empty cells render nothing.}
\label{fig:gallery}
\end{figure*}

\paragraph{Finding elements without the source program.} At test time there is no $y^\star$ to define the reference elements, so \texttt{findings} and \texttt{fit} build them from the pixels of $x$. The background is the most frequent border color. A palette of up to 64 colors comes from flat areas, and every pixel takes the nearest palette color, with antialiased edge pixels taking the ink color they blend with. Connected pixels of one color form a region, and nearby glyphs form one text region. Ink of $x$ with no render pixel of the same color within 2\,px is reported as missing.

\paragraph{Results by turn budget.} \cref{tab:agent} gives the numbers behind \cref{fig:agent}, and \cref{fig:agentex} shows one run. At two turns, a few large regressions raise Sonnet's mean LPIPS above its draft, although most images improve.

\section{More qualitative examples}\label{app:qual}
The qualitative figure (\cref{fig:qual}) shows one image per language. \cref{fig:gallery} adds ten more from the five benchmarks of the main tables. The project page shows more examples on all five benchmarks.

\end{document}